\documentclass[12pt]{article}
\usepackage{changepage}
\usepackage[utf8]{inputenc}
\usepackage{geometry}
\usepackage{setspace}
\usepackage{dcolumn}
\usepackage[english]{babel}
\usepackage{caption}
\usepackage{longtable}
\usepackage{subcaption}
\newcolumntype{L}{>{\centering\arraybackslash}m{7cm}}
\usepackage{wrapfig}
\usepackage{threeparttable}
\usepackage{setspace}
\usepackage{verbatim}
\usepackage{fancyvrb}
\usepackage{float}
\usepackage{makecell}
\usepackage{amsmath}
\usepackage{amssymb}
\usepackage{enumitem}
\usepackage{tabularx}
\usepackage{todonotes}
\usepackage{tikz}
\usetikzlibrary{arrows.meta,positioning}
\usepackage[hyphens]{url}
\usepackage{soul}
\usepackage[T1]{fontenc}
\usepackage{graphicx}
\graphicspath{{figures/}}
\usepackage[affil-it]{authblk}

\usepackage{multirow}
\usepackage{booktabs}
\usepackage{array}
\usepackage{arydshln}

\newcolumntype{M}[1]{>{\centering\arraybackslash}m{#1}}
\newcolumntype{Y}{>{\raggedright\arraybackslash}X}
\newcommand{\kzCatalog}{192,934}

\newcommand{\kzHalfRandomStock}{0.12}

\newcommand{\kzCovRankCov}{20.6}
\newcommand{\kzAbsCovRankCov}{74.4}

\newcommand{\kzCovRankStock}{1.03}
\newcommand{\kzAbsCovRankStock}{2.22}
\newcommand{\kzHalfCovRankStock}{0.57}

\newcommand{\kzStockRankStock}{0.54}
\newcommand{\kzAbsStockRankStock}{1.54}
\newcommand{\kzHalfStockRankStock}{0.49}

\newcommand{\kzGroupCovCov}{6.3}

\newcommand{\kzGroupStockCov}{3.1}

\newcommand{\kzGroupStockNov}{5.7}

\newcommand{\kzMidCov}{19.3}

\newcommand{\kzMidStock}{0.76}

\newcommand{\kzObservedCov}{4.4}
\newcommand{\kzAbsObservedCov}{23.4}

\newcommand{\kzHalfObservedStock}{0.12}

\newcommand{\kzCovMedian}{68}
\newcommand{\kzStockMedian}{35}

\newcommand{\kzOverlap}{38}

\newcommand{\kzMidMedian}{64}
\newcommand{\kzNinetyMedian}{55}

\newcommand{\kzCovPeakRate}{35}

\newcommand{\kzNovPeakRate}{56.5}

\newcommand{\kzMethodMaxMove}{1.3}

\renewcommand{\thetable}{\arabic{table}}
\renewcommand{\thefigure}{\arabic{figure}}

\usepackage[authoryear]{natbib}
\usepackage[section]{placeins}

\usepackage{hyperref}
\newcommand{\appref}[2][]{\hyperref[#2]{\mbox{#1\ref*{#2}}}}
\usepackage{xcolor}

\hypersetup{
  pdftitle    = {Multilingual Content Production with AI Assistance}
}

\usepackage{mathpazo}
\usepackage{microtype}
\usepackage{sectsty}
\usepackage{caption}
\usepackage{subcaption}
\allsectionsfont{\raggedright}
\renewcommand{\footnotesize}{\fontsize{10}{12}\selectfont}
\AddToHook{cmd/@footnotetext/before}{\def\footnotesize{\setstretch{1}\fontsize{11}{13.2}\selectfont}}
\AddToHook{cmd/@footnotetext/after}{\let\footnotesize\layoutfootnotesize}
\AddToHook{env/figure/begin}{\let\small\footnotesize}
\AddToHook{env/table/begin}{\let\small\footnotesize}
\usepackage{xcolor}
\definecolor{manuscriptlink}{HTML}{1F4E79}
\hypersetup{colorlinks=true,linkcolor=manuscriptlink,citecolor=manuscriptlink,urlcolor=manuscriptlink,filecolor=manuscriptlink,anchorcolor=manuscriptlink}

\newcommand{\manuscripttitle}[2]{%
  \begin{center}
  \setstretch{1.1}
  {\fontsize{16}{20}\selectfont\bfseries #1\par}
  \vspace{6pt}
  {\fontsize{16}{20}\selectfont\bfseries #2\par}
  \end{center}
  \vspace{12pt}
}
\newcommand{\figurenotes}[1]{%
  \par\smallskip
  \begin{minipage}{\linewidth}
  \footnotesize\setstretch{1}\textit{Notes:} #1
  \end{minipage}
}

\newcommand{\fullref}[3][]{\hyperref[#2]{\mbox{#3~\ref*{#2}#1}}}

\newcommand{\authorseparator}{\hspace{3em}}
\newcommand{\preprintdate}{December 2, 2026}
\newcommand{\preprinttitle}[2]{%
  \vspace*{32pt}
  \begin{center}
    \setstretch{1}
    {\fontsize{17.28}{21}\selectfont\bfseries #1\par}
    \vspace{24pt}
    {\normalfont\fontsize{12}{15}\selectfont
      #2\par
      \vspace{10pt}
      \preprintdate\par}
    \vspace{20pt}
  \end{center}
}

\addto\extrasenglish{%
}

\addto\extrasenglish{%
}

\addto\extrasenglish{%
}

\newcommand{\code}[1]{\path{#1}}

\newcommand{\stock}{\text{knowledge stock}}

\title{Multilingual Content Production with AI Assistance}

\newcommand{\paperauthors}{Kai Zhu\authorseparator Kai Gu\authorseparator Lorenzo Lupo}
\author{\paperauthors}
\hypersetup{pdfauthor={\paperauthors}}

\date{\preprintdate}

\begin{document}
\hypersetup{pageanchor=false}
\pagenumbering{gobble}
\thispagestyle{empty}
\pdfbookmark[0]{Main manuscript}{arxiv-main}

\preprinttitle{Multilingual Content Production with AI Assistance}{\paperauthors}

\begin{abstract}
\setstretch{1.15}
\noindent We examine what AI-assisted translation contributes to reader access and the knowledge stock on multilingual platforms. Using multilingual embeddings and large language models, we compare assisted and independently written Wikipedia articles in ten languages, each paired with its English reference. After accounting for article characteristics, assisted articles contain about 27\% more information in the target language because they carry over more from English. They add about half as much information beyond the English reference, and the pairwise knowledge stock is about 9\% smaller. A reader of the target language alone finds more, while a reader or an AI system drawing on both languages finds less across the pair. These findings support evaluating assistance by what readers can access and what assisted articles add to the knowledge stock.
\end{abstract}
\clearpage
\pagenumbering{arabic}
\hypersetup{pageanchor=true}

\section{Introduction}
\label{sec:introduction}

AI content tools are now built into many digital platforms. Notion, Zendesk, and Shopify offer built-in assistance for content creation, Upwork's AI assistant supplies drafts that freelancers can edit and develop for client projects, and Wikipedia's Content Translation tool supplies machine-translated paragraphs that contributors can edit before publication.\footnote{\href{https://www.notion.com/help/notion-ai-faqs}{Notion} supports drafting, editing, and translation of workspace content; \href{https://support.zendesk.com/hc/en-us/articles/9409324793498-Creating-help-center-content-using-ticket-data-and-generative-AI}{Zendesk} drafts help-center articles from support tickets; \href{https://help.shopify.com/en/manual/products/details/product-descriptions/shopify-magic}{Shopify} generates product descriptions from merchant-supplied details. See also the documentation for \href{https://support.upwork.com/hc/en-us/articles/22983791592595-How-to-use-Uma-Upwork-s-Mindful-AI-as-a-freelancer}{Upwork's AI assistant} and \href{https://www.mediawiki.org/wiki/Help:Content_translation/Translating}{Wikipedia's Content Translation}.} In each setting, contributors can revise and extend AI-supplied material to create content that others can read, build on, and reuse.

What such content contributes matters for digital platform governance. We focus on knowledge platforms, where contributors create, maintain, and disseminate information resources. These platforms have two objectives. They serve readers by making information accessible, and they develop their knowledge stock by adding facts, explanations, and context that existing accounts lack. Platform stewards and contributing communities need to know how assisted production serves each objective.

\begin{figure}[htbp]
\caption{Reader access and pairwise knowledge stock}
\label{fig:informational_comparison}
\centering
\begingroup
\setstretch{1}
\definecolor{diagramline}{HTML}{77818A}
\definecolor{coveragecol}{HTML}{4F7396}
\definecolor{stockcol}{HTML}{A03830}
\definecolor{sharedcol}{HTML}{9CAF88}
\definecolor{plainfill}{HTML}{F1F2F3}
\begin{tikzpicture}[
  x=1cm,y=1cm,
  font=\fontsize{9.5}{11.5}\selectfont,
  category/.style={align=center,inner sep=5pt,minimum height=1.05cm,
    text width=5.6cm,draw=diagramline,line width=.45pt,rounded corners=2pt},
  measure/.style={align=center,text width=6.0cm,font=\fontsize{9.5}{11.5}\selectfont}
]
\path[use as bounding box] (-.05,-.25) rectangle (14.95,-5.95);

\node[font=\bfseries] at (3.45,-.6) {English reference};
\node[font=\bfseries] at (11.3,-.6) {Target-language article};

\node[category,fill=sharedcol!28] (shareds) at (3.45,-1.9) {Shared information};
\node[category,fill=sharedcol!28] (sharedt) at (11.3,-1.9) {Shared information};
\draw[diagramline,densely dashed,line width=.7pt] (shareds.east) -- (sharedt.west);
\node[category,fill=plainfill] (sonly) at (3.45,-3.4) {Information only in the\\English reference};
\node[category,fill=plainfill] (novel) at (11.3,-3.4) {Target-novel content};

\draw[stockcol,line width=1.1pt,rounded corners=3pt]
  (.15,-1.1) -- (6.95,-1.1) -- (6.95,-2.65) -- (14.8,-2.65) -- (14.8,-4.15)
  -- (6.95,-4.15) -- (6.95,-5.8) -- (.15,-5.8) -- cycle;
\node[measure,text=stockcol] at (3.45,-4.95)
  {\textbf{Pairwise knowledge stock}\\what a reader of\\both languages can use};

\draw[coveragecol,line width=1.1pt,rounded corners=3pt]
  (7.85,-1.1) rectangle (14.55,-5.8);
\node[measure,text=coveragecol] at (11.2,-4.95)
  {\textbf{Target-language coverage}\\what a reader of the\\target language can use};
\end{tikzpicture}
\endgroup
\figurenotes{Coverage (shared information plus target-novel content) is what a reader of the target language can use; pairwise stock (the English reference plus target-novel content) is what a reader of both languages can use.}
\end{figure}
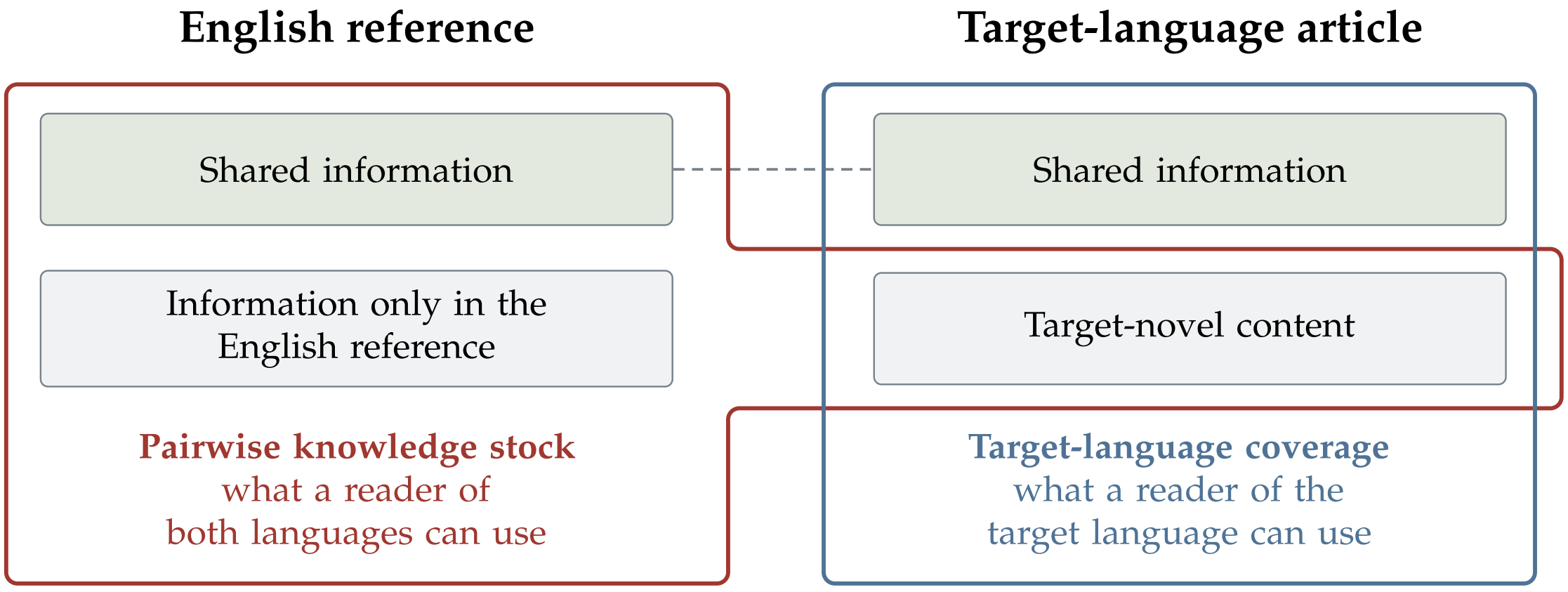

Multilingual knowledge platforms make these two objectives concrete. A contributor who translates an English article makes its information available to readers of another language. A contributor can also add information that the English article lacks. The Italian article on verjuice, for example, records that the verjuice of San Miniato was recognized in 2009 as a traditional food product of Tuscany, and the English article does not mention it.\footnote{Italian Wikipedia, \emph{Agresto}, and English Wikipedia, \emph{Verjuice}, as of November 11, 2026. The pair is part of our fact sample.} Both contributions expand what target-language readers can access; additions beyond the English reference also extend the information held across the two articles. We call information common to the target article and its English reference \emph{shared information}, and additions beyond the reference \emph{target-novel content} (\fullref{fig:informational_comparison}{Figure}). \emph{Target-language coverage} captures what target-language readers can access: shared information plus target-novel content. \emph{Pairwise knowledge stock} captures what the two articles hold together: the full English reference plus target-novel content.

The two objectives serve two readers. A reader of the target language alone, such as a Spanish speaker who reads no English, can use only what the target article contains. A reader of both languages, whether a bilingual person, an editor, or an AI system that retrieves articles in both, can draw on what the two articles hold together. AI systems are increasingly able to answer questions in one language with information from another, potentially allowing more readers to access information across languages \citep{ki2026waldo}. Evidence from Wikipedia shows that machine-translation deployment can increase content production across language communities \citep{companion2024paradox}. Translation's contribution to the two objectives depends on how much information new articles transfer from their English references and how much they add beyond them.

A machine-translated draft gives contributors a starting point that can shape where they direct their effort. Existing content can stimulate further editing \citep{aaltonen2016cumulative,zhu2020content}, and it can also discourage further contributions \citep{nagaraj2021information}. A machine-translated draft could leave contributors more time to consult other sources, so that assisted articles transfer more and add at least as much. It could instead concentrate their work on completing what the draft supplies, so that they transfer more and add less. These possibilities motivate three questions. First, do assisted articles make more information available in the target language than independently written articles? Second, do an assisted article and its English reference together hold as much information as an independently written article and its reference? If not, which articles and what information account for the difference? Third, does the difference persist as articles are edited, and does it change when more capable translation technology becomes available?

In a large-scale computational study, we compare 386,106 Wikipedia articles in ten target languages. Half were published through Wikipedia's Content Translation (CX) tool and half were written independently. We use a multilingual embedding model to match sentences that say the same thing across languages. These matches show what the target article shares with its English reference, what it adds, and what it leaves out.

A single sentence can carry over one fact from English and add another. In about 5,000 article pairs, we use large language models to break the text into individual factual statements and check which ones appear in both articles. Wikipedia articles stay open to editing, so we use revision histories to repeat the sentence comparison up to nearly two years after publication.

Assisted articles contain about 27\% more information in the target language than independently written articles, after accounting for source size, language, topic, and publication year. The difference comes from transfer: assisted articles share more information with their English references. They contain about half as much target-novel content, and the pairwise knowledge stock is about 9\% smaller. The same pattern appears when we compare sentences and when we compare individual facts, and in the sentence comparison the shortfall in target-novel content remains nearly two years after publication.

Both differences vary across articles. The coverage advantage grows with the length of the English reference, and for the shortest references assisted articles contain less information than independently written articles. The pairwise knowledge-stock shortfall is smallest in STEM topics and largest in Culture, and it appears in all ten languages, though its size varies widely.

A language community can add what it knows about the places, institutions, and events of the countries linked to its language, as the Italian article on verjuice does for San Miniato. We call target-novel facts whose meaning depends on such a country's context \emph{locally grounded facts}. In Spanish, French, Italian, and Chinese articles on subjects associated with countries linked to the language, such as Italian articles on Italian subjects, assisted articles contain fewer locally grounded facts, and this difference accounts for nearly two-thirds of the shortfall in target-novel facts.

Translation tools keep improving, and the differences we measure could narrow or widen as they do. More capable technology could leave contributors more time for additions, or it could lead them to publish more of the translated source and add less. We examine one such improvement: in January 2019, the Wikimedia Foundation added Google Translate to CX as an optional machine translation engine. Around this integration, the coverage advantage of assisted articles grew by nearly one sentence, through more shared information, and the pairwise knowledge-stock shortfall widened by 0.4 sentences. Both differences moved further in the direction of the overall pattern: more transfer and fewer additions.

Because the two differences depend on the article in different ways, which articles receive assistance matters. Wikipedia already steers this choice: the Content Translation dashboard suggests articles missing from a contributor's language. With the same amount of assistance, suggesting articles based on the characteristics of their English references can yield more than four times the coverage gain of Wikipedia's observed allocation and preserve more knowledge stock.

The study contributes to research on collective knowledge production. Earlier studies show that existing material can shape subsequent editing and contribution activity \citep{aaltonen2016cumulative,zhu2020content,nagaraj2021information}. We observe the content of what is then produced: how much an article transfers from the supplied material, how much it adds, and what each means for reader access and the pairwise knowledge stock. Research on multilingual Wikipedia documents informational differences across languages \citep{hecht2010tower,bao2012omnipedia}. We relate those differences to the workflow that produced each article and follow them after publication. The comparison covers an AI workflow that contributors have adopted and whose output they edit. The study also shows that multilingual embeddings and large language models can measure transfer and additions across languages in several hundred thousand articles.

The findings also speak to research on individual output and collective diversity under AI assistance \citep{doshi2024generative,zhou2024generative,ashkinaze2025ideas,zhou2025frontier}. Two accounts can become more alike because one transfers more of the other, because it adds less of its own, or both, and our measures separate these cases. The analysis of locally grounded facts then examines what those additions contain.

For platform stewards and contributing communities, the findings inform two choices: where to use assistance and how to support contributors' additions \citep{tiwana2010platform,wareham2014design}. Translation can widen reader access, and tools that help contributors find additional sources and local context could support the additions that extend the knowledge stock. Tracking coverage, target-novel content, and pairwise stock lets communities evaluate both objectives.

\fullref{sec:theory}{Section} develops the framework for evaluating reader access and contributions to the knowledge stock. \fullref{sec:setting}{Section} describes Wikipedia's translation tool and editorial workflow. \fullref{sec:data}{Section} describes sample construction, content measurement, and the empirical comparison. \fullref{sec:results}{Section} presents the empirical findings. \fullref{sec:suggestions}{Section} uses the estimates to compare rules for suggesting articles. \fullref{sec:discussion}{Section} discusses the implications and concludes.

\section{Framework}
\label{sec:theory}

Evaluating assisted production for both objectives requires separating two kinds of information in an article: what it transfers from its reference and what it adds. Both kinds serve a reader of the target language, but only additions extend what a reader of both languages can use, and assistance could affect them differently. This section defines coverage and the pairwise knowledge stock, sets out how assistance could change each, and describes how the difference could vary across articles and over time.

Consider a target-language article and the English article on the same subject, which serves as its reference (\fullref{fig:informational_comparison}{Figure}). Part of what the target article says also appears in the reference, and part does not. The recognition of San Miniato's verjuice, which the Italian article records and the English article lacks, belongs to the second part. For article pair $i$, \emph{shared information}, $R_{T,i}$, counts the first part, and \emph{target-novel content}, $N_{T,i}$, counts the second, the information the target article adds beyond its reference. \emph{Target-language coverage} is what a reader of the target language can use:
\begin{equation}
C_i=R_{T,i}+N_{T,i}.
\label{eq:coverage-decomposition}
\end{equation}
Separating the two components shows whether greater coverage comes from fuller transfer of existing information, from more additions beyond the reference, or from both.

Coverage describes the target article on its own. A reader who can also use the English article has more: everything in the reference plus what the target article adds. \emph{Pairwise knowledge stock} approximates what a reader of both languages can use:
\begin{equation}
K_i=F_{S,i}+N_{T,i},
\label{eq:pairwise-stock}
\end{equation}
where $F_{S,i}$ counts the information in the English reference. The stock includes the full reference, even the parts the target article leaves untranslated. Shared information is already in the reference, so for a given reference fuller transfer raises target-language coverage alone, while an addition raises both coverage and the pairwise stock.

Each measure answers to one of the two readers. For a reader of the target language alone, the English article is out of reach, so a transferred sentence is worth as much as an added one, and coverage counts both. For a reader of both languages, a transferred sentence is already available in the English article, so the pairwise stock counts what the target article adds. Most readers lie between these two ends, depending on how much of the English article they can use. Bilingual readers, editors, and translators already draw on both articles, and AI systems that answer questions across languages could let more readers do so. Many readers still use one language alone. A platform serves both kinds of reader, so we evaluate assistance against each objective.

Assistance affects the two components differently. A machine-translated draft supplies what the English article contains, so it supports transfer directly. Its relation to additions is less clear. Information-systems research distinguishes knowledge creation, transfer, and application as related processes supported by technology \citep{alavi2001review}, and platform-governance research links a platform's technical design and contribution rules to how its ecosystem develops \citep{tiwana2010platform,wareham2014design}. A tool built for transfer could help or hinder what contributors add, and earlier research supports each possibility.

In the first, a supplied draft helps contributors add. Research on Wikipedia finds that accumulated article content stimulates subsequent editing \citep{aaltonen2016cumulative,zhu2020content}. A machine-translated draft could work the same way: it gives the article a structure, shows what is missing, and leaves the contributor time to consult other sources. If assistance reduces the work of transferring existing information, contributors may give more attention to supplying missing facts and context. Assisted articles would then offer both more coverage and more additions, and both readers would gain.

In the second, a supplied draft leads contributors to add less. Evidence from OpenStreetMap shows that more complete information seeding can discourage subsequent contributions \citep{nagaraj2021information}. In assisted writing, contributors may concentrate on checking claims, correcting language, and completing the supplied account. This work can make the article more useful to readers of the target language while adding little that the English article lacks. Assisted articles would then offer more coverage and fewer additions: the reader of the target language would gain, and the reader of both languages would find less.

The difference could also vary across articles. A long English article offers more to transfer, while a short one offers little, so the coverage advantage could grow with the length of the reference. Contributors writing in different languages and on different topics may know different amounts beyond the English article, so the shortfall in additions could vary across them. If it does, which articles receive assistance shapes what each reader gains.

Two articles with equally many additions can add different things. Studies of multilingual Wikipedia show that accounts of the same subject can differ in geographically and culturally specific facts and context \citep{hecht2010tower,bao2012omnipedia,miquelribe2018culture}. The knowledge stock counts how much information the accounts hold, and informational diversity concerns how that information differs across contexts and perspectives. We characterize the additions as well as count them, asking how many depend on the context of countries linked to the target language. If assisted articles add less of this local context, the shortfall falls on what a language community knows about its own countries.

The difference between workflows can also change after publication and as the tool improves. Published articles stay open to editing, so later contributors could supply what assisted articles lack at publication, or the gap could persist. Better translation technology makes transfer easier, which separates the two possibilities: under the first, contributors gain time for additions; under the second, a more complete draft leads them to add less. Wikipedia's records let us follow articles as they develop and compare articles published before and after Google Translate became available in CX.

\section{Setting}
\label{sec:setting}

We study AI-assisted content production on Wikipedia, a large, collaboratively maintained encyclopedia that serves a vast readership and supplies content for language-model training and retrieval-based systems \citep{touvron2023llama,lewis2020retrieval}. Wikipedia has a separate edition for each language, such as Spanish Wikipedia. Each edition has its own articles and editorial practices, and links connect articles about the same subject across languages. A contributor writing in one language can draw on an article in another, making that article's information available to readers of their language and adding facts and context of their own.

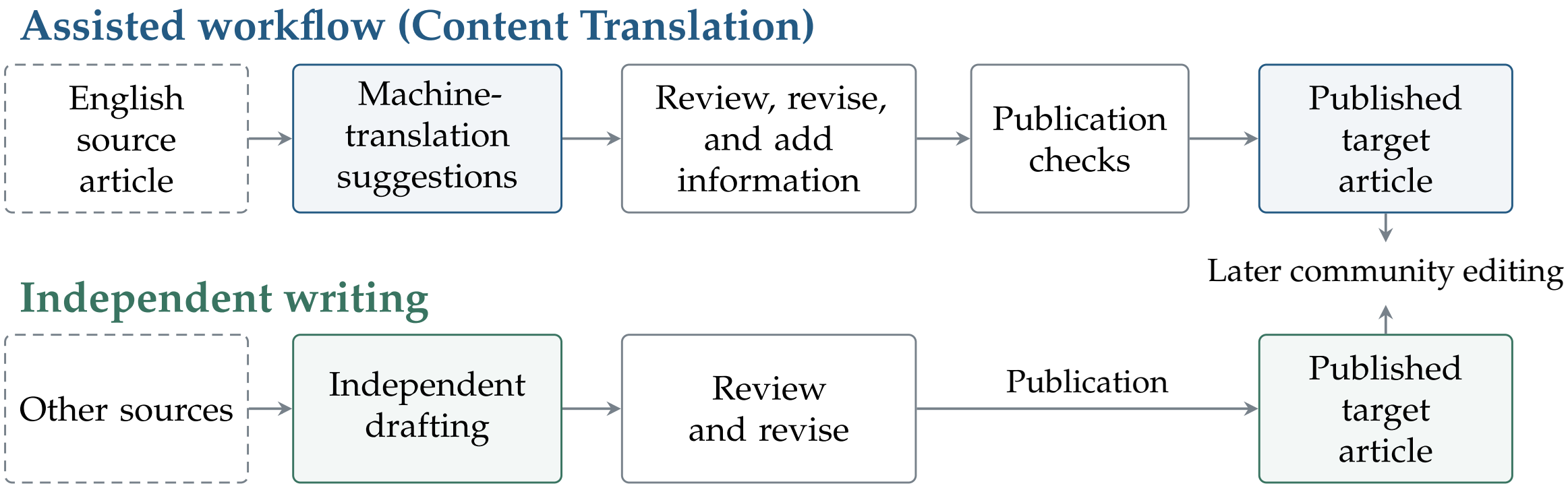
\begin{figure}[htbp]
\caption{Article creation workflows on Wikipedia}
\label{fig:cx_workflow}
\centering
\begingroup
\setstretch{1}
\definecolor{workflowblue}{HTML}{245A83}
\definecolor{workflowgreen}{HTML}{397461}
\definecolor{diagramline}{HTML}{77818A}
\begin{tikzpicture}[
  x=1cm,y=1cm,
  font=\fontsize{9.5}{11.5}\selectfont,
  box/.style={draw=diagramline,rounded corners=2pt,line width=.55pt,
    align=center,minimum height=1.45cm,inner sep=4pt},
  input/.style={box,densely dashed},
  flow/.style={-{Stealth[length=4pt,width=4pt]},draw=diagramline,line width=.7pt},
  small/.style={font=\fontsize{9}{11}\selectfont}
]
\path[use as bounding box] (-.05,-.3) rectangle (14.95,-5.3);

\node[anchor=west,text=workflowblue,font=\bfseries] at (0,-.65) {Assisted workflow (Content Translation)};
\node[input,text width=2.1cm] (source) at (1.2,-1.75) {English source\\article};
\node[box,draw=workflowblue,fill=workflowblue!6,text width=2.35cm] (mt) at (4.15,-1.75) {Machine-translation\\suggestions};
\node[box,text width=2.6cm] (edit) at (7.5,-1.75) {Review, revise,\\and add\\information};
\node[box,text width=1.85cm] (check) at (10.55,-1.75) {Publication\\checks};
\node[box,draw=workflowblue,fill=workflowblue!6,text width=2.2cm] (mtout) at (13.55,-1.75) {Published target\\article};
\draw[flow] (source) -- (mt);
\draw[flow] (mt) -- (edit);
\draw[flow] (edit) -- (check);
\draw[flow] (check) -- (mtout);

\node[anchor=west,text=workflowgreen,font=\bfseries] at (0,-3.35) {Independent writing};
\node[input,text width=2.1cm] (other) at (1.2,-4.4) {Other sources};
\node[box,draw=workflowgreen,fill=workflowgreen!6,text width=2.35cm] (draft) at (4.15,-4.4) {Independent\\drafting};
\node[box,text width=2.6cm] (iedit) at (7.5,-4.4) {Review and revise};
\node[box,draw=workflowgreen,fill=workflowgreen!6,text width=2.2cm] (iout) at (13.55,-4.4) {Published target\\article};
\draw[flow] (other) -- (draft);
\draw[flow] (draft) -- (iedit);
\draw[flow] (iedit) -- node[above,small] {Publication} (iout);

\node[small,align=center] (later) at (13.55,-3.075) {Later community editing};
\draw[flow] (mtout.south) -- (later.north);
\draw[flow] (iout.north) -- (later.south);
\end{tikzpicture}
\endgroup
\figurenotes{In the assisted route, contributors select, revise, omit, and supplement machine-translated source material. Dashed boxes are inputs.}
\end{figure}

CX builds machine translation into article creation. Machine translation is an established application of AI: the Transformer architecture underlying modern language models was introduced and evaluated on translation tasks \citep{vaswani2017attention,touvron2023llama}. It also has economic consequences: on an e-commerce platform, improved machine translation increased international trade \citep{brynjolfsson2019translation}. On Wikipedia, the technology supports the transfer of information across languages within a human editorial workflow.

CX displays the source article beside an editable target workspace. In the desktop workflow, contributors work paragraph by paragraph. For each paragraph they choose whether to start from a machine translation, where one is available, from the original text, or from an empty paragraph. The machine translation supplies initial wording, which contributors review and revise. Contributors decide how much of the source to transfer, which passages to omit, and what facts or context to add before publication (\fullref{fig:cx_workflow}{Figure}).\footnote{See MediaWiki's documentation on \href{https://www.mediawiki.org/wiki/Help:Content_translation/Translating}{the translation workflow} and \href{https://www.mediawiki.org/wiki/Help:Content_translation/Translating/Initial_machine_translation}{initial paragraph options}.}

Platform stewards and language communities shape the assistance available and the review expected before publication. CX tracks the proportion of machine-translated text that a contributor leaves unchanged and uses warnings or publication restrictions to encourage revision. Language communities can seek adjustments to these limits to reflect their editorial needs.\footnote{The documented default desktop limits block publication when 95\% or more of the document consists of unmodified machine translation and flag paragraphs retaining more than 85\%. See MediaWiki's \href{https://www.mediawiki.org/wiki/Help:Content_translation/Translating/Translation_quality}{translation quality documentation}. These defaults can vary by edition.} After publication, articles stay open to community editing, so others can revise them and add to them.

The assistance available also changes as translation technology develops. Before 2019, CX drew on translation engines such as Apertium and Yandex, whose accuracy and language coverage were limited \citep{companion2024paradox}. In January 2019, the Wikimedia Foundation integrated Google Translate's neural machine translation into CX, giving contributors a more capable option.\footnote{See the \href{https://wikimediafoundation.org/news/2019/01/09/you-can-now-use-google-translate-to-translate-articles-on-wikipedia/}{Wikimedia Foundation announcement of January 9, 2019}.} Its use remained optional, and the engines available varied across language pairs. The assisted articles in our sample, published from 2016 to 2024, span both periods. We use this integration to examine whether and in which direction the differences between assisted and independently written articles changed when more capable assistance became available.

Wikipedia's records make transfer and additions observable in routine use of the platform. CX records identify the articles published through the assisted workflow (\fullref{fig:cx_workflow}{Figure}). Wikidata links connect both assisted and independently written articles to the English article about the same entity.\footnote{Workflow records identify CX publication, not how much machine text a contributor kept, and independently written articles may draw on outside translation. Each article is compared with the English article on its own subject.} Retained revisions let us compare articles at the same age.

\section{Methods}
\label{sec:data}

\subsection{Sample}

We compare the content of assisted and independently written articles in ten Wikipedia language editions.\footnote{The ten editions are German, Spanish, French, Italian, Dutch, Polish, Portuguese, Russian, Swedish, and Chinese.} Each observation pairs a target-language article with the English article about the same entity, which serves as the reference for separating shared information from target-novel content (\fullref{fig:informational_comparison}{Figure}). The comparison is observational: it sets assisted articles beside independently written ones, accounting for differences in source size, language edition, topic, and publication year.

We begin with 628,746 candidate articles, half from each workflow, and remove those that lack the data we need, duplicates, articles outside the topic classification, articles that appear in both workflows, and very short articles. Both the English reference and the target article must contain at least three sentences 30 days after publication. These restrictions leave 448,846 eligible article pairs. Within each combination of language edition, broad topic, and publication year, we then keep every article from the smaller workflow and draw the same number at random from the larger. The primary sample contains 386,106 article pairs published from 2016 through 2024, 193,053 in each workflow, so the two workflows have the same mix of editions, topics, and years. \appref[Appendix~]{app:sample-construction} documents the sampling procedure, and \appref[Appendix~Table~]{tab:descriptive} reports raw means.

The primary comparisons use both articles as they stood about 30 days after the target article was published, so both workflows are observed at the same age.\footnote{We date publication by the first CX-tagged revision for assisted articles and by the earliest retained revision for independently written ones. \appref[Appendix~]{app:source-provenance} documents revision selection and timing limits.} To see whether the differences persist as the articles evolve, we repeat the comparison with both articles as they stood at later dates, up to about two years after publication.

The complementary fact sample consists of the primary-sample article pairs for which fact-level annotations are available: 4,911 pairs in Spanish, French, Italian, and Chinese. It combines a source-country sample and a target-country sample, defined by whether an article is associated with countries linked to English or to the respective target language. \fullref{tab:sample}{Table} summarizes the samples and their roles.

\begin{table}[htbp]
\centering
\caption{Analytic samples and their roles}
\label{tab:sample}
\small
\begin{tabularx}{\textwidth}{@{}l r Y@{}}
\toprule
Sample & Article pairs & Role in the study \\
\midrule
Primary sample (10 editions) & 386,106 & All four outcomes\\
\addlinespace[2pt]
Fact sample (4 editions) & 4,911 & Same outcomes at the fact level\\
\addlinespace[2pt]
Target-country sample & 2,294 & Geographic content of target-novel facts\\
\addlinespace[2pt]
Balanced cohort (8 editions) & 242,781 & Target-novel content and coverage from publication to day 720\\
\addlinespace[2pt]
Google Translate integration & 104,428 & Workflow gap around January 2019\\
\bottomrule
\end{tabularx}
\par\vspace{6pt}
\begin{minipage}{\textwidth}
\footnotesize\emph{Notes:} Both articles have at least three sentences at day 30. The primary sample has 193,053 articles in each workflow; \appref[Appendix~Table~]{tab:descriptive} gives the split for the other samples.
\end{minipage}
\end{table}

\subsection{Measurement}
\label{sec:unique}
\label{sec:semantic-matching}
\label{sec:validation}

We measure the quantities defined in our framework with two AI methods that compare meaning across languages: a multilingual embedding model for sentences and large language models for individual facts. Both separate the information two articles share from the information the target article adds, even when the articles express it in different words and languages. Each quantity is a count of sentences or of individual factual statements. Target-language coverage, $C_i$, counts the target article's units; shared information, $R_{T,i}$, counts those with a counterpart in the English reference; target-novel content, $N_{T,i}$, counts those without one; and $F_{S,i}$ counts the units in the English reference.

We compare sentences in the primary sample and individual factual statements in the fact sample. For the sentence comparison, the Qwen3 embedding model, with 600 million parameters, maps English and target-language sentences into a shared multilingual space, where sentences with the same meaning lie close together. This lets us compare all 386,106 article pairs.

For article pair $i$, let $\mathbf{t}_{ij}$ and $\mathbf{s}_{ik}$ denote the embeddings of target sentence $j$ and English sentence $k$, and let $\ell(i)$ denote the target-language edition. We classify a target sentence as unmatched when its cosine divergence from the most similar English sentence exceeds the edition-specific threshold:
\begin{equation}
N_{T,i}=\sum_{j=1}^{C_i}\mathbf{1}\!\left\{
1-\max_k\cos(\mathbf{t}_{ij},\mathbf{s}_{ik})>\theta_{\ell(i)}
\right\}.
\label{eq:sentence-matching}
\end{equation}
The thresholds $\theta_{\ell(i)}$ are estimated from divergence scores pooled across both workflows and held fixed for the eligible sample, so assisted and independently written articles in an edition are classified by the same threshold. Shared information, $R_{T,i}$, counts the target sentences whose closest English sentence falls within that threshold. \appref[Appendices~]{app:embedding} and~\appref{app:threshold} detail the embedding implementation, threshold construction, and sensitivity checks.

A single sentence can combine claims that also appear in the English reference with claims that do not. The complementary fact analysis separates such claims using the InfoGap procedure \citep{samir2024locating}. Large language models break both articles into atomic factual statements and judge whether each statement is expressed in the other language version. Counting these statements gives each measure at the level of individual claims.

The two measures have complementary strengths. The sentence comparison covers all 386,106 article pairs, but it can count a sentence as shared even when the sentence carries a small addition. The fact comparison catches such additions, but it is available for 4,911 pairs. Where both are available, they agree: divergence computed from sentences and from facts has a Spearman correlation of 0.76 (\appref[Appendices~]{app:infogap} and~\appref{app:measurement-example}). We use the fact sample to check the pooled workflow comparisons and to examine locally grounded additions. The suggestion scenarios use the sentence measures from the primary sample.

\subsection{Comparison}
\label{sec:estimation}

We estimate the same regression for each outcome, on the same articles and with the same controls. Coverage is the sum of shared information and target-novel content, so the differences in these two components add up exactly to the difference in coverage, showing how much of the coverage advantage comes from each component. For each sentence-level outcome $Y_i$, we estimate by ordinary least squares:
\begin{equation}
Y_i=\alpha+\beta\,MT_i+f\!\left(\log(1+F_{S,i})\right)
       +\gamma_{\ell(i)}+\lambda_{k(i)}+\tau_{y(i)}+\varepsilon_i,
\label{eq:main_spec}
\end{equation}
where $MT_i$ equals one for assisted articles and zero for independently written articles, so $\beta$ is the assisted-minus-independent difference in published content, conditional on the controls. $F_{S,i}$ is the number of sentences in the English reference. Longer references give an article more to transfer, so we adjust for reference length flexibly: $f$ is a smooth curve in the logarithm of reference length, estimated as a cubic B-spline to allow for a nonlinear relationship. \appref[Appendix~]{app:source-comparability} reports robustness checks using other specifications. The terms $\gamma$, $\lambda$, and $\tau$ denote fixed effects for target-language edition, topic, and publication year.

For fact outcomes, the spline uses source-fact counts, and an additional fixed effect distinguishes articles sampled for their association with source-language countries from those sampled for target-language countries. The pooled comparisons in \fullref{sec:r_efficiency}{Section} use heteroskedasticity-robust (HC3) standard errors. Comparisons by source size, topic, and language edition cluster standard errors by Wikidata entity, because the same subject can appear in several editions, and each table and figure note states its method. Clustering the pooled comparisons by entity or by publication month leaves the differences precisely estimated (\appref[Appendix~]{app:dependence}). We also report each difference relative to the independent-group mean of the same outcome, the average for independently written articles in the same sample: the coverage advantage of 4.67 sentences, for example, is about 27\% of that mean.

Contributors choose whether to translate and what to translate, and these choices may reflect differences in expertise, available sources, and intended contributions. To partly mitigate this concern, we also report a robustness check with contributor fixed effects (\appref[Appendix~]{app:contributor-checks}). The comparisons therefore describe what the two workflows produce as contributors actually use them.

\section{Results}
\label{sec:results}

Following the three questions, we first compare target-language coverage and pairwise knowledge stock, using shared information and target-novel content to explain how the two relate. We then examine how these differences vary across article characteristics and what kinds of information account for the shortfall in target-novel content. Finally, we follow the differences as articles evolve and as more capable translation became available.

\subsection{Coverage and knowledge stock}
\label{sec:r_efficiency}
\label{sec:r_information}
\label{sec:r_divergence}

Assisted articles make more information available in the target language. At day 30, they contain 4.67 more sentences than independently written articles (95\% CI $[4.54,4.81]$) and 8.03 more facts ($[5.76,10.30]$), so a reader of the target language finds about 27\% more under either measure (\fullref{tab:pooled-composition}{Table}).

\begin{table}[htbp]
\caption{Pooled differences in coverage and informational composition}
\label{tab:pooled-composition}
\centering\small
\setlength{\tabcolsep}{4pt}
\begin{tabular}{@{}lrrrr@{}}
\toprule
Outcome & Difference & 95\% CI & \makecell[c]{Independent\\mean} & \makecell[c]{Relative\\difference} \\
\midrule
\multicolumn{5}{l}{\emph{Sentences ($N=386,106$)}} \\
Target-language coverage & $+4.67$ & [4.54, 4.81] & 17.13 & $+27.3$\% \\
\quad Shared information & $+7.77$ & [7.65, 7.88] & 11.57 & $+67.2$\% \\
\quad Target-novel content & $-3.10$ & [-3.16, -3.03] & 5.57 & $-55.6$\% \\
Pairwise knowledge stock & $-3.10$ & [-3.16, -3.03] & 33.58 & $-9.2$\% \\
\addlinespace[4pt]\multicolumn{5}{l}{\emph{Facts ($N=4,911$)}} \\
Target-language coverage & $+8.03$ & [5.76, 10.30] & 29.40 & $+27.3$\% \\
\quad Shared information & $+13.73$ & [11.80, 15.66] & 17.29 & $+79.4$\% \\
\quad Target-novel content & $-5.71$ & [-6.67, -4.75] & 12.10 & $-47.1$\% \\
Pairwise knowledge stock & $-6.10$ & [-7.15, -5.06] & 78.53 & $-7.8$\% \\
\bottomrule
\end{tabular}
\par\vspace{6pt}
\begin{minipage}{\textwidth}
\footnotesize\setstretch{1}\emph{Notes:} Assisted-minus-independent differences from Equation~\eqref{eq:main_spec}, with 95\% confidence intervals. Relative differences divide by the independent-group mean.
\end{minipage}
\end{table}

The additional coverage comes from transfer. Assisted articles contain 7.77 more shared sentences ($[7.65,7.88]$) and 3.10 fewer target-novel sentences ($[3.03,3.16]$). For facts, the differences are 13.73 more shared ($[11.80,15.66]$) and 5.71 fewer target-novel ($[4.75,6.67]$). The target-novel shortfall is 56\% of the independent-group mean for sentences and 47\% for facts, so assisted articles add about half as much beyond the English reference.

Assisted articles are both less likely to add anything beyond the English reference and add less when they do (\fullref{tab:planned-novelty-distribution}{Table}). They are 21.5 percentage points less likely to contain any target-novel sentence ($[21.3,21.8]$), and those with any have 2.9 fewer ($[2.8,3.0]$). Smaller additions account for about three-fifths of the sentence shortfall, and the lower share of articles with any addition accounts for the rest. Nearly every article contains some target-novel facts (94\% of independent and 90\% of assisted articles), so for facts smaller additions account for nine-tenths of the shortfall (\appref[Appendix~]{app:novelty-margins}).

\begin{table}[htbp]
\caption{Incidence and amount of target-novel content}
\label{tab:planned-novelty-distribution}
\centering\small
\setlength{\tabcolsep}{4pt}
\begin{tabular}{@{}lrrrrr@{}}
\toprule
Outcome & Difference & 95\% CI & \makecell[c]{Independent\\mean} & \makecell[c]{Assisted\\mean} & $N$ \\
\midrule
\multicolumn{6}{l}{\emph{Sentences}} \\
Any target-novel content (\%) & $-21.5$ & [-21.8, -21.3] & 80.1 & 59.2 & 386,106 \\
Positive-count mean & $-2.9$ & [-3.0, -2.8] & 7.0 & 4.3 & 268,800 \\
Overall mean & $-3.1$ & [-3.2, -3.0] & 5.6 & 2.5 & 386,106 \\
\addlinespace[4pt]\multicolumn{6}{l}{\emph{Facts}} \\
Any target-novel content (\%) & $-5.8$ & [-7.3, -4.2] & 94.2 & 89.5 & 4,911 \\
Positive-count mean & $-5.7$ & [-6.7, -4.7] & 12.8 & 7.8 & 4,519 \\
Overall mean & $-5.7$ & [-6.7, -4.8] & 12.1 & 7.0 & 4,911 \\
\bottomrule
\end{tabular}
\par\vspace{6pt}
\begin{minipage}{\textwidth}
\footnotesize\setstretch{1}\emph{Notes:} Any target-novel content is the share of articles with at least one target-novel unit; positive-count means use only those articles. Controls as in \fullref{tab:pooled-composition}{Table}; 95\% confidence intervals clustered by entity.
\end{minipage}
\end{table}

With comparable article characteristics, a reader of both languages therefore finds less across an assisted article and its English reference: the pairwise knowledge stock is 3.10 sentences smaller (95\% CI $[3.03,3.16]$), about 9\% of the independent-group mean, and 6.10 facts smaller ($[5.06,7.15]$), about 8\%.

These differences are robust: each holds under alternative source-size adjustments, finer topic controls, source-timing restrictions, and different sentence-similarity thresholds (\appref[Appendices~]{app:source-comparability}, \appref{app:finer-topics}, \appref{app:source-timing-checks}, and \appref{app:threshold}), and when we compare articles written by the same contributor (\appref[Appendix~]{app:contributor-checks}).

\FloatBarrier
\subsection{Heterogeneity across articles}
\label{sec:r_heterogeneity}

The pooled differences average over very different articles. Some English references are long and others short, and contributors writing in different languages and on different topics may know different amounts beyond them. Our framework suggested that the coverage advantage could grow with the length of the reference and that the shortfall in additions could vary across topics and languages.

\begin{figure}[htbp]
\caption{Coverage and pairwise knowledge stock across source-size groups}
\label{fig:efficiency}
\centering
\includegraphics[width=0.98\textwidth]{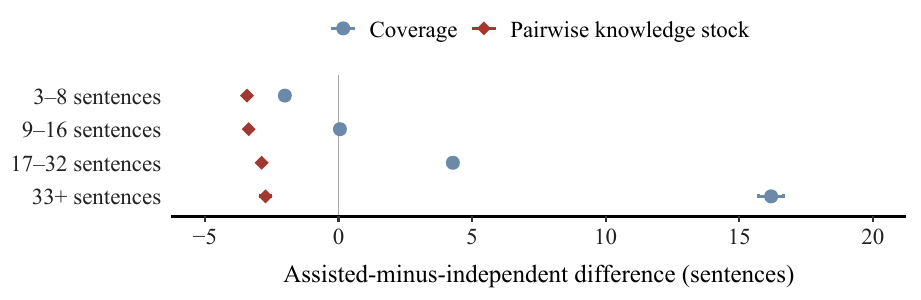}
\figurenotes{Differences in sentences, estimated separately by length of the English reference, with 95\% confidence intervals clustered by entity.}
\end{figure}

The coverage advantage depends on how much there is to transfer, and the stock shortfall hardly does (\fullref{fig:efficiency}{Figure}). For the shortest references, with 3--8 sentences, assisted articles have 2.01 fewer sentences of coverage than independently written ones; for references with at least 33 sentences, they have 16.19 more. The stock shortfall stays between 2.7 and 3.4 sentences in every group.

\begin{figure}[!t]
\caption{Pairwise knowledge-stock shortfalls across Wikipedia topics}
\label{fig:novelty-topics}
\centering
\includegraphics[width=6.15in]{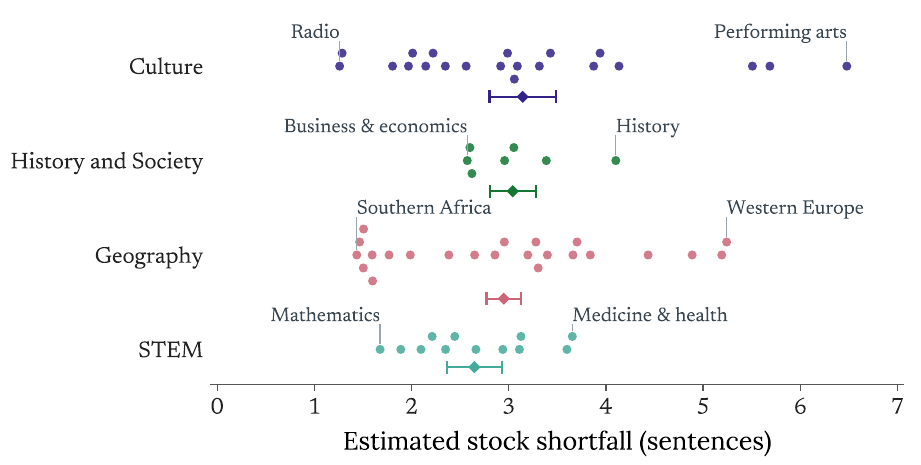}
\figurenotes{Each circle is one subtopic's stock shortfall in sentences; diamonds are topic means with 95\% confidence intervals clustered by entity. Labels mark the smallest and largest subtopic in each topic.}
\end{figure}

The stock shortfall varies more across topics than across reference lengths. \fullref{fig:novelty-topics}{Figure} groups 63 subtopics under four topics in Wikimedia's classification.\footnote{See \href{https://meta.wikimedia.org/wiki/Research:Language-Agnostic_Topic_Classification/Taxonomies}{Wikimedia's topic taxonomy}. \fullref{fig:novelty-topics}{Figure} omits the Software subtopic because its five article pairs were insufficient to estimate the adjusted comparison.} The shortfall is smallest in STEM, at 2.65 sentences on average across subtopics, and largest in Culture, at 3.14, with Geography (2.95) and History and Society (3.04) in between. Within each topic, subtopics vary widely: performing arts has the largest shortfall (6.48 sentences), and mathematics and physics the smallest (1.68 and 1.89). The pattern fits a simple reading: mathematics and physics, whose facts are much the same in every country, lose the least, while cultural subjects, where a language community often adds what it knows about its own country, lose more.

\begin{figure}[!htbp]
\caption{Coverage and pairwise knowledge stock across language editions}
\label{fig:edition-comparison}
\centering
\includegraphics[width=0.98\textwidth]{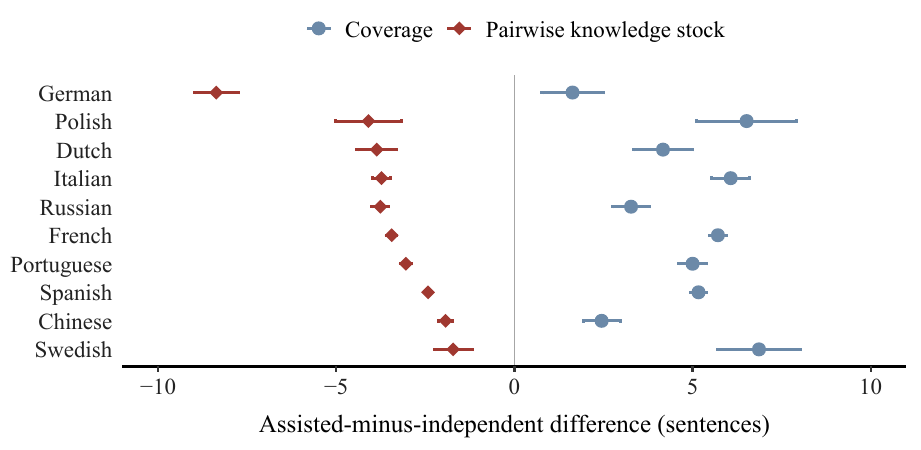}
\figurenotes{Differences in sentences, estimated separately by edition, with 95\% confidence intervals clustered by entity. Editions are ordered by the stock shortfall.}
\end{figure}

The same direction holds in every language. In all ten, assisted articles have greater coverage and a smaller pairwise stock, and the sizes differ (\fullref{fig:edition-comparison}{Figure}). The coverage advantage ranges from 1.63 sentences in German to 6.87 in Swedish, and the stock shortfall from 8.37 sentences in German, 23\% of the independent-group mean, to 1.72 in Swedish, 4\%.

Across all three dimensions, the stock difference always points the same way: assisted articles have a smaller pairwise stock in every source-size group, subtopic, and language edition. Its size, by contrast, shows interesting heterogeneity: it differs several-fold across subtopics and languages, so where assistance is used shapes how much the knowledge stock loses.

\FloatBarrier
\subsection{Local context in missing additions}
\label{sec:r_cultural}
\label{sec:cultural}
\label{sec:method_cultural}

The topic pattern suggests that much of the shortfall concerns local context, which we now measure directly. By local context we mean what a language community knows about its own country. For an Italian article, these are facts tied to Italy, such as the recognition of San Miniato's verjuice as a traditional product of Tuscany. We call a target-novel fact \emph{locally grounded} when its meaning depends on a country linked to the article's language, such as Spain or the countries of Hispanic America for Spanish.

Two AI methods make this measurement possible. First, a classifier predicts which countries an article concerns from its links and the Wikidata entities they point to. Because it relies on links, it treats articles in every language the same way, as in language-agnostic topic classification \citep{johnson2021languageagnostic}. We use it to select the target-country sample: 2,294 Spanish, French, Italian, and Chinese articles whose subjects the classifier associates with Spain, France, Italy, or China, matching their language. Second, a large language model reads each target-novel fact in these articles and decides whether its meaning is tied to a country linked to the article's language (locally grounded), to an English-speaking country (source-country), to another country (other-country), or to none (general). It applies a replacement test, asking whether the statement would become false or change materially if the country were different. A named place, institution, law, award, or event can tie a fact to a country (\appref[Appendices~]{app:topic_country}, \appref{app:cultural-prompt}, and~\appref{app:cultural-validation}).

\begin{figure}[htbp]
\caption{Local context in the target-novel fact gap}
\label{fig:cultural}
\centering
\includegraphics[width=0.98\textwidth]{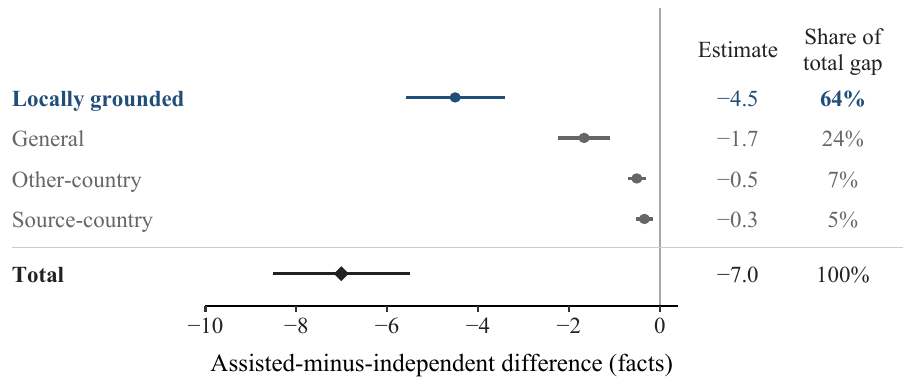}
\figurenotes{Differences in target-novel facts per article, with 95\% confidence intervals; shares are each category's part of the total gap. 2,294 target-country article pairs in Spanish, French, Italian, and Chinese.}
\end{figure}

Most of the shortfall is local. Assisted articles contain 4.5 fewer locally grounded facts per article (95\% CI $[3.4,5.6]$), against an average of 9.5 in independent articles (\fullref{fig:cultural}{Figure}). That is about 64\% of the total shortfall of 7.0 target-novel facts. The other categories are also lower in assisted articles, but each accounts for a quarter or less of the gap: 1.7 fewer general facts, 0.5 fewer other-country facts, and 0.3 fewer source-country facts (\appref[Appendix~Table~]{tab:cultural_details}).

This is the shortfall our framework anticipated. An assisted article starts from the English text, and such local facts enter only when the contributor adds them. Earlier studies find that accounts in different languages vary in this kind of context \citep{hecht2010tower,bao2012omnipedia,miquelribe2018culture}, so the shortfall reduces informational diversity across languages as well as the knowledge stock.

\FloatBarrier
\subsection{Persistence after publication}
\label{sec:r_temporal}

Published articles stay open to editing, so later contributors could add the target-novel content that assisted articles lack. To see whether they do, we use revision histories to recover each article and its English reference as they stood at six ages: at publication and 30, 60, 180, 360, and 720 days later. We follow the 242,781 articles in the primary sample that we observe at all six ages. They come from eight editions; French and Russian drop out because one or both workflows have no articles observed at every age. Because the articles are the same at every age, any change in the gap comes from editing after publication.

At every age, assisted articles contain less target-novel content than independent articles: 2.54 fewer sentences at publication, 2.88 at day 30, and 2.72 at day 720 (\fullref{tab:balanced-results}{Table}). They also keep their coverage advantage, with 4.03 more target-language sentences at day 720.

\begin{table}[htbp]
\caption{Coverage and target-novel content in a balanced article cohort}
\label{tab:balanced-results}
\centering\small
\setlength{\tabcolsep}{4pt}
\begin{tabular}{@{}lrrrrr@{}}
\toprule
Article age & Coverage & Shared & Target-novel & \makecell[c]{Independent\\mean} & Relative \\
\midrule
Publication & $+6.49$ (0.09) & $+9.03$ (0.08) & $-2.54$ (0.03) & 4.32 & $-58.7$\% \\
Day 30 & $+4.51$ (0.09) & $+7.39$ (0.08) & $-2.88$ (0.04) & 5.36 & $-53.8$\% \\
Day 60 & $+4.34$ (0.09) & $+7.23$ (0.08) & $-2.89$ (0.04) & 5.46 & $-52.9$\% \\
Day 180 & $+4.21$ (0.10) & $+7.04$ (0.08) & $-2.84$ (0.04) & 5.64 & $-50.3$\% \\
Day 360 & $+4.12$ (0.10) & $+6.92$ (0.08) & $-2.80$ (0.04) & 5.86 & $-47.8$\% \\
Day 720 & $+4.03$ (0.10) & $+6.75$ (0.08) & $-2.72$ (0.05) & 6.17 & $-44.0$\% \\
Change, 30--720 & $-0.48$ (0.04) & $-0.64$ (0.04) & $+0.16$ (0.02) & --- & $+9.8$ pp \\
\bottomrule
\end{tabular}
\par\vspace{6pt}
\begin{minipage}{\textwidth}
\footnotesize\setstretch{1}\emph{Notes:} The same 242,781 articles in eight editions at each age, each compared with the English reference at that date. Differences in sentences, standard errors in parentheses; Relative is the target-novel difference as a share of the independent-group mean.
\end{minipage}
\end{table}

Later editing closes little of the gap. From day 30 to day 720 it shrinks by 0.16 sentences (95\% CI $[0.11,0.21]$; \appref[Appendix~]{app:persistence-change}), about a twentieth of the day-30 gap. Independent articles keep growing over the same period, from 5.36 to 6.17 target-novel sentences. The gap therefore falls from 54\% to 44\% of the independent-group mean, a narrowing of 9.8 percentage points ($[9.1,10.4]$).

The gap set at creation lasts. Two years after publication, an assisted article still holds just over half the target-novel content of an independent article. Support for additions has to reach contributors while they write the article, because later editing does not make up the difference.

\FloatBarrier
\subsection{Google Translate integration}
\label{sec:r_did}

More capable translation technology could leave contributors more time for additions, or lead them to publish more of the translated source and add less. Google Translate integration in January 2019 lets us examine how the coverage advantage and the pairwise knowledge-stock shortfall changed after it.

We compare 104,428 articles from the primary sample published between 12 months before and 18 months after integration, each measured at 30 days old, so each reflects the translation options available when it was written. We estimate
\begin{equation}
Y_i=\beta MT_i+\delta\bigl(MT_i\times Post_{m(i)}\bigr)
+f\!\left(\log(1+F_{S,i})\right)+\gamma_{\ell(i)}+\lambda_{k(i)}
+\tau_{m(i)}+\varepsilon_i.
\label{eq:did}
\end{equation}
The interaction coefficient $\delta$ measures how much the gap between assisted and independent articles changed after integration. The model includes the same source-size spline and the edition and topic controls as before, and publication-month effects absorb changes that affect both workflows alike (\appref[Appendix~]{app:integration}). Before integration the gap holds steady: the 11 earlier monthly differences are jointly indistinguishable from zero for each outcome ($p$ between 0.33 and 0.36; \fullref{tab:fig7-summary}{Table}), so a change after integration marks a break from that path.

\begin{figure}[htbp]
\caption{Changes in coverage and pairwise knowledge stock around the January 2019 Google Translate integration}
\label{fig:did_summary}
\centering
\begin{subfigure}[t]{0.48\textwidth}
\centering
\includegraphics[width=\linewidth]{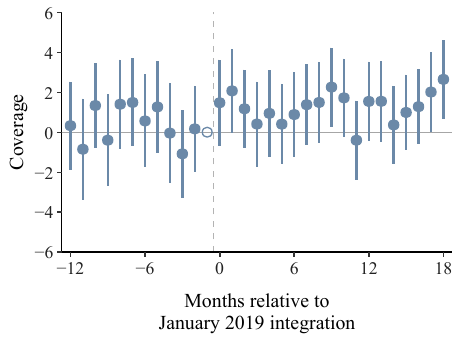}
\caption{Coverage}
\end{subfigure}
\hfill
\begin{subfigure}[t]{0.48\textwidth}
\centering
\includegraphics[width=\linewidth]{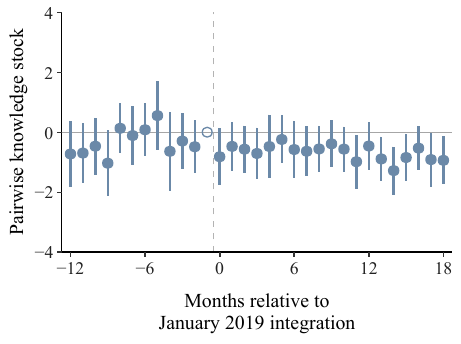}
\caption{Pairwise knowledge stock}
\end{subfigure}
\figurenotes{Workflow gap by publication month relative to month $-1$ (open marker), in sentences, with 95\% confidence intervals. Google Translate became available in CX at month 0.}
\end{figure}

Integration widened both differences beyond their existing size. In the pooled comparison, assisted articles have a coverage advantage of about 4.7 sentences and a target-novel shortfall of about 3.1 (\fullref{tab:pooled-composition}{Table}). After integration, the coverage advantage grows by a further 0.90 sentences (95\% CI $[0.29,1.51]$), because assisted articles transfer 1.30 more sentences of shared information ($[0.77,1.83]$). The target-novel shortfall widens by 0.40 sentences ($[0.11,0.70]$), about an eighth of its pooled size, and the pairwise knowledge-stock shortfall widens by the same amount (\fullref{tab:fig7-summary}{Table}; \fullref{fig:did_summary}{Figure}).

Google Translate could have freed contributors to add more of their own; instead, assisted articles carried more of the translated source and added less. Translation technology keeps improving, so each improvement may widen coverage and, without support for additions, deepen the shortfall in what contributors add.

\begin{table}[htbp]
\caption{Pre/post changes in the assisted--independent gap around Google Translate integration}
\label{tab:fig7-summary}
\centering\small
\setlength{\tabcolsep}{4pt}
\begin{tabular}{@{}lrrr@{}}
\toprule
Outcome & Gap change & 95\% CI & \makecell[c]{Joint pretrend\\$p$-value} \\
\midrule
\multicolumn{4}{l}{\emph{Sentences ($N=104,428$)}} \\
Target-language coverage & $+0.90$ & $[0.29, 1.51]$ & 0.33 \\
\quad Shared information & $+1.30$ & $[0.77, 1.83]$ & 0.33 \\
\quad Target-novel content & $-0.40$ & $[-0.70, -0.11]$ & 0.34 \\
Pairwise knowledge stock & $-0.40$ & $[-0.70, -0.11]$ & 0.36 \\
\bottomrule
\end{tabular}
\par\vspace{6pt}
\begin{minipage}{\textwidth}
\footnotesize\setstretch{1}\emph{Notes:} Pre/post interactions from Equation~\eqref{eq:did}, in sentences, with 95\% confidence intervals clustered by entity and publication month. $Post$ covers months $0$ to $+18$; the pretrend $p$-value jointly tests the 11 pre-event interactions.
\end{minipage}
\end{table}

\FloatBarrier

\section{Scenarios}
\label{sec:suggestions}

We compare rules Wikipedia could use to suggest articles for AI-assisted translation while keeping the share of assisted articles fixed. The coverage ranking gives priority to articles with the largest predicted gains in target-language coverage. The stock ranking gives priority to articles with the largest predicted gains in pairwise knowledge stock.

The two rankings favor different articles because length matters for one outcome and topic for the other. The coverage advantage of assisted articles grows with the length of the English reference, so the coverage ranking leans toward long references. The shortfall in pairwise knowledge stock varies little with reference length but considerably by topic, from the smallest in mathematics to the largest in the performing arts (\fullref{sec:r_heterogeneity}{Section}).

Wikipedia's Content Translation dashboard already suggests articles missing from a contributor's language edition. Contributors can browse suggestions by topic or use community lists, such as lists of vital articles.\footnote{See MediaWiki's \href{https://www.mediawiki.org/wiki/Translation_suggestions:_Topic-based_\%26_Community-defined_lists}{project page} and \href{https://www.mediawiki.org/wiki/Translation_suggestions:_Topic-based_\%26_Community-defined_lists/How_to_use_the_features}{filter guide}.} In a field experiment with about 12,000 editors on French Wikipedia, a missing article was 3.2 times as likely to be created when it was recommended \citep{wulczyn2016growing}.

We use gradient-boosted models to predict coverage and target-novel content, fitting a separate model for each workflow and outcome. We train the models on 193,172 article pairs and rank articles by the difference in the two workflows' predictions. We evaluate the rankings on the remaining \kzCatalog{} pairs.

Each rule assigns assistance to 15\% of the held-out catalog, close to the share of new articles created with Content Translation in 2022--2024.\footnote{Content Translation accounted for 14.7\% of articles created in 2022--2024 in the Wikipedias covered by Krishna Chaitanya Velaga (2025), \href{https://analytics.wikimedia.org/published/reports/content_translation/topic_diversity_analytics_2025_T383868.html}{\textit{Topic diversity of articles created (2016--2024)}}. The analysis covers more editions than our ten.} The random benchmark draws uniformly from the full catalog. For the observed benchmark, we give each article originally created with AI-assisted translation the same chance of retaining assistance, so the expected assistance rate is the same.\footnote{About half the articles in the held-out catalog received assistance. Giving each of those articles about a three-in-ten chance of retaining assistance brings the expected assistance rate to 15\% across the catalog.}

In our framework, both readers can use the target-language article. They differ in how much they can draw on the English reference. Let $p$ be the share of the information found only in the English reference that a reader can obtain, whether directly or through an AI system. If $C_i$ is target-language coverage and $K_i$ is pairwise knowledge stock, the reader can access
\begin{equation}
(1-p)\,C_i+p\,K_i=C_i+p(K_i-C_i).
\label{eq:reach}
\end{equation}
The coverage ranking serves a reader who can use only the target article ($p=0$). The stock ranking serves a reader who can use both articles in full ($p=1$). \appref[Appendix~]{app:suggestions} explains how we evaluate the rules and reports results for other assistance rates, readers with partial access to English, and additional scenarios, including a rule that suggests the longest English references first.

What readers gain depends on whether the suggested articles would have been written anyway. When assisted articles replace independently written ones, readers of the target language gain information carried over from English and lose some of what independent writing would have added. Readers who can use both articles in full already have the English reference, so for them the difference is the shortfall in target-novel content. When the articles would otherwise have been absent, everything in the target articles increases coverage, and what they add beyond the English references increases pairwise knowledge stock. \fullref{tab:suggestions}{Table} reports both cases.

\begingroup
\setstretch{1}
\begin{table}[H]
\centering
\caption{Projected changes in coverage and pairwise knowledge stock at 15\% assistance}
\label{tab:suggestions}
\small
\setlength{\tabcolsep}{3pt}
\begin{tabularx}{\textwidth}{@{}Yrrrr@{}}
\toprule
 & \multicolumn{2}{c}{Replaces an independent article} & \multicolumn{2}{c}{Would otherwise not exist}\\ \cmidrule(lr){2-3}\cmidrule(l){4-5}
Allocation & Coverage & Knowledge stock & Coverage & Knowledge stock\\
\midrule
Random suggestion & $+4.2$ & $-1.33$ & $+22.6$ & $+1.12$\\
Observed allocation scaled to 15\% & $+4.4$ & $-1.34$ & $+23.4$ & $+1.14$\\
Coverage ranking & $+20.6$ & $-1.03$ & $+74.4$ & $+2.22$\\
Stock ranking & $+10.9$ & $-0.54$ & $+37.5$ & $+1.54$\\
\bottomrule
\end{tabularx}
\figurenotes{Percentage changes from each rule's catalog without assistance (192,934 held-out article pairs). \appref[Appendix~Table~]{tab:suggestions-full} reports intervals and target-novel content.}
\end{table}

\endgroup

In the replacement case, both rankings raise coverage more and preserve more stock than either benchmark. Coverage rises by \kzCovRankCov\% under the coverage ranking, compared with \kzObservedCov\% under the observed allocation scaled to the same assistance rate. The stock ranking limits the stock loss to \kzStockRankStock\%, compared with \kzCovRankStock\% under the coverage ranking.

When assisted articles would otherwise have been absent, all four rules in \fullref{tab:suggestions}{Table} raise coverage and stock. The coverage ranking gives the largest gains on both measures. Coverage rises by \kzAbsCovRankCov\%, compared with \kzAbsObservedCov\% under the observed allocation. Pairwise knowledge stock rises by \kzAbsCovRankStock\%, compared with \kzAbsStockRankStock\% under the stock ranking. The coverage ranking also gives the larger projected stock gain of the two rankings when half the assisted articles would otherwise have been absent.

At the same assistance rate, the coverage ranking gives readers of the target language more information than the observed allocation in both cases. For readers who can use both languages, the choice between the two rankings depends on how often assisted articles would have been written anyway. A field experiment like the one by \citet{wulczyn2016growing} could help Wikipedia learn how often a suggestion leads to an article that would otherwise have been absent.

\FloatBarrier
\section{Discussion}
\label{sec:discussion}
\label{sec:conclusion}

On a multilingual platform, a new article can carry over what articles in other languages already hold, or add what they lack. Across ten Wikipedia languages, AI-assisted translation shifts new articles toward carrying over: assisted articles contain about 27\% more information than independently written ones and about half as much target-novel content. A reader of the target language alone finds more; a reader of both languages finds 8\% to 9\% less across the pair. In the target-country sample, nearly two-thirds of the missing additions are local context, and the shortfall lasts nearly two years after publication.

Assistance could have pushed contributors either way. Existing content can stimulate further editing \citep{aaltonen2016cumulative,zhu2020content}, so a draft could free contributors to add more. More complete seeding can also discourage contributions \citep{nagaraj2021information}, so a draft could keep contributors busy finishing it. In Wikipedia's translation workflow the evidence fits the second, and Google Translate moved both differences further in that direction. This outcome is not built into the technology. How a tool presents its draft and what it asks of contributors could shift their effort between finishing the draft and adding to it, so platforms can shape which possibility prevails.

For platform stewards and contributing communities, the heterogeneity results show where assistance helps most \citep{tiwana2010platform,wareham2014design}: coverage gains are largest for long English references, and the shortfall in additions is smallest in STEM topics. The scenarios in \fullref{sec:suggestions}{Section} suggest that Wikipedia could increase target-language coverage by changing which articles it recommends at the same assistance rate. Which of the two rankings does more for pairwise knowledge stock depends on how many assisted articles would otherwise have been written independently. Workflow designs could also help contributors find local sources and missing context. Because better translation technology widened both differences, platforms need to track coverage, target-novel content, and contributor effort as their tools change.

AI systems that work across languages are changing how readers reach information. Systems that answer a question in one language with information from another could let many target-language readers draw on everything the two articles hold \citep{ki2026waldo}. For those readers, a translated sentence repeats what the system could already convey from English, while an addition, such as the Italian article's record of San Miniato's verjuice, holds what only the target-language article has. Language models still often favor sources in the language of the question \citep{sharma2025faux,ki2026nepotism,ki2026waldo}, and many readers use one language alone. Both objectives remain important, but their roles are shifting: coverage serves readers who stay with one language, and the knowledge stock sets what readers working across languages can reach. When assisted articles would otherwise have been written independently, ranking for readers who can obtain about three-quarters of the information found only in English yields nearly as much target-language coverage as the coverage ranking (\appref[Appendix~]{app:ladder}).

Whether AI-assisted production succeeds depends on which reader counts. Counting what an AI tool helps contributors produce shows only the gain to readers of the target language. Multilingual embeddings and large language models now make it feasible to measure what each reader gains at scale and to compare rules for where to use assistance, wherever production records, a reference, and the output can be linked, from Wikipedia to localized support documentation. Platforms that govern AI-assisted production need to evaluate both reader access and contributions to the knowledge stock, and to support contributors' additions.


\clearpage
\setstretch{1.1}

\clearpage
\ADLinactivate
\pagenumbering{arabic}
\pdfbookmark[0]{Online appendix}{arxiv-appendix}
\hypersetup{pageanchor=false}
\setcounter{equation}{0}
\renewcommand*{\theHequation}{companion.\arabic{equation}}
\setcounter{footnote}{0}
\setstretch{1.15}
\manuscripttitle{Electronic Companion}{Multilingual Content Production with AI Assistance}

\begingroup
\setstretch{1.0}\small
\let\companionaddvspace\addvspace
\renewcommand{\addvspace}[1]{\companionaddvspace{0.3em}}
\section*{\contentsname}
\makeatletter
\@starttoc{atoc}
\makeatother
\endgroup
\newpage
\appendix
\makeatletter
\let\originaladdtocontents\addtocontents
\renewcommand{\addtocontents}[2]{\ifstrequal{#1}{toc}{\originaladdtocontents{atoc}{#2}}{\originaladdtocontents{#1}{#2}}}
\makeatother
\setcounter{table}{0}
\setcounter{figure}{0}
\renewcommand{\thetable}{A.\arabic{table}}
\renewcommand{\thefigure}{A.\arabic{figure}}
\section{Data}
\label{app:sample-measures}

\subsection{Samples}
\label{app:sample-construction}

Each observation pairs a target-language article with the English article on the same subject, identified by its Wikidata entity (QID). The ten target editions are German, Spanish, French, Italian, Dutch, Polish, Portuguese, Russian, Swedish, and Chinese. Assisted articles were published through Content Translation (CX), and independent articles were written without it. Pairs in the two groups need not share the same English article.

We start from 628,746 candidate records, half from each workflow. We keep articles with sentence similarity scores, pageview data, and a valid topic, remove duplicate entities, non-article pages, and known overlap between workflows, and require at least three sentences in both the English and the target article at day 30 (\fullref{tab:sample_ledger}{Table}). The three-sentence minimum on the target removes more independent articles, 15.5\% of the remaining candidates against 2.7\% of assisted ones, so the comparisons describe articles that reach three sentences, whichever workflow produced them. Within each cell of edition, broad topic, and publication year, we keep the smaller workflow group in full and draw the same number at random from the larger one. The draw yields 386,106 pairs, 193,053 in each workflow. Spanish and French articles make up 58\% of the sample, and Culture articles 47\%.

\begin{table}[htbp]
\centering
\caption{Primary sample construction}
\label{tab:sample_ledger}
\small
\begin{tabularx}{\textwidth}{Yrrr}
\toprule
Stage & Assisted & Independent & Combined\\
\midrule
Candidate records & 314,373 & 314,373 & 628,746\\
Sentence scores available & 291,853 & 296,089 & 587,942\\
Duplicate entities removed & 290,485 & 295,444 & 585,929\\
Pageview data available & 282,789 & 270,628 & 553,417\\
Valid topic and article page & 277,218 & 267,273 & 544,491\\
Overlap between workflows removed & 277,193 & 267,248 & 544,441\\
At least three English sentences & 262,086 & 229,454 & 491,540\\
At least three target sentences & 254,928 & 193,918 & 448,846\\
Balanced draw & 193,053 & 193,053 & 386,106\\
\bottomrule
\end{tabularx}
\par\vspace{6pt}
\begin{minipage}{\textwidth}
\footnotesize\emph{Notes:} Rows apply the restrictions in order, before the stratified draw. Only assisted records can be screened for non-article pages, because the original metadata give source titles only for them.
\end{minipage}
\end{table}

\fullref{tab:descriptive}{Table} lists the analytic samples and their raw means. The fact sample, the balanced cohort, and the contributor sample are subsets of the primary sample defined by available annotations, revision histories, and creator records, so their workflow groups differ in size. The relative differences in the main text instead divide a conditional coefficient by the independent-group mean.

\begin{table}[htbp]
\centering
\caption{Analytic samples and descriptive means}
\label{tab:descriptive}
\small
\begin{tabularx}{\textwidth}{Yrr}
\toprule
Population or benchmark & Assisted & Independent \\
\midrule
\multicolumn{3}{l}{\textit{Panel A: Article-pair populations}}\\
Primary sample: ten editions, $N=386,106$ & 193,053 & 193,053\\
Fact sample: four editions, $N=4,911$ & 2,287 & 2,624\\
Target-country sample, $N=2,294$ & 1,091 & 1,203\\
Balanced cohort: eight editions, $N=242,781$ & 114,658 & 128,123\\
Contributors in both workflows: 3,462 contributors, $N=144,397$ & 100,188 & 44,209\\
Google Translate integration: months $[-12,+18]$ around January 2019 & \multicolumn{2}{r}{104,428 combined}\\
\midrule
\multicolumn{3}{l}{\textit{Panel B: Means in the sentence sample}}\\
Source sentences & 30.12 & 28.02\\
Target sentences (coverage) & 22.91 & 17.13\\
Target-novel sentences & 2.53 & 5.57\\
SDI & 0.1514 & 0.4075\\
\midrule
\multicolumn{3}{l}{\textit{Panel C: Means in the fact sample}}\\
Source facts & 65.21 & 66.43\\
Target facts (coverage) & 40.71 & 29.40\\
Target-novel facts & 6.99 & 12.10\\
\bottomrule
\end{tabularx}
\par\vspace{6pt}
\begin{minipage}{\textwidth}
\footnotesize\emph{Notes:} Panel A counts article pairs; Panels B and C report raw means per article. SDI is the sentence divergence index in Equation~\eqref{eq:sdi}. Integration months are publication months relative to January 2019.
\end{minipage}
\end{table}

\subsection{Topics and countries}
\label{app:topic_country}

Topic labels come from a classifier based on each article's outgoing links, grouped under Wikimedia's four broad topics: Culture, Geography, History and Society, and STEM. The topic figure in the main text uses the subtopics within these groups, taken from the English article and applied to both workflows (\fullref{app:native-topics}{Appendix}).

A second classifier predicts which countries an article concerns from its links and the Wikidata entities they point to. Each article falls into one group: target country, source country, other country, or general, for articles with no prediction. The source countries are the United States, the United Kingdom, Canada, and Australia. The target countries are Germany, Spain, France, Italy, the Netherlands, Poland, Portugal, Russia, Sweden, and China, one for each edition. Target-country membership takes precedence over source-country membership. These groups select the source-country and target-country samples (\fullref{app:cultural}{Appendix}).

\subsection{Article versions}
\label{app:horizons}
\label{app:source-provenance}

We observe each pair at publication and about 30, 60, 180, 360, and 720 days later, using the most recent revision of each article at or before each date. For assisted articles, publication is the first revision carrying a CX tag; for independent articles, it is the earliest retained revision. Imported histories or earlier uses of a page can place this date before the article's content was written. The main comparisons use day 30.

\label{app:temporal-simulation}
\label{app:balanced-horizons}
\label{app:temporal}
\label{app:persistence-change}
The persistence comparison follows the articles observed at all six ages, each with its day-30 controls (\fullref{app:cross-sectional}{Appendix}) and HC3 intervals at each age. Because the English article is updated too, a target statement stops counting as target-novel once the same information appears in the English article, even if the target statement itself is unchanged. For the change from day 30 to day 720, we take the difference between the two ages' coefficients and cluster by entity, which accounts for observing the same articles twice; the change relative to the independent-group mean also includes the uncertainty in each age's mean. Using every snapshot available at each age, without requiring complete histories, gives a target-novel shortfall between 2.55 and 3.09 sentences at every age.

\section{Measurement}
\label{app:measurement}

Both outcomes require separating what a target article shares with its English reference from what it adds. We do this with sentences in all ten editions and with individual facts in four.

\subsection{Sentence matching}
\label{app:text-construction}
\label{app:embedding}
\label{app:sentence-measures}

We compare running prose: extraction removes tables, infoboxes, references, lists, and auxiliary sections. HanLP splits Chinese text into sentences, and NLTK's tokenizers split the other languages.

Each sentence becomes a vector from Qwen3-Embedding-0.6B \citep{app-zhang2025qwenembedding}, a multilingual embedding model that places sentences with the same meaning close together across languages. For each target sentence we find the most similar English sentence in the paired article, and for each English sentence the most similar target sentence. With source embeddings $\mathbf{s}_k$ and target embeddings $\mathbf{t}_j$, the divergences are
\begin{equation}
d_{Tj}=1-\max_k\frac{\mathbf{t}_j^{\mathsf T}\mathbf{s}_k}
{\|\mathbf{t}_j\|\,\|\mathbf{s}_k\|},\qquad
d_{Sk}=1-\max_j\frac{\mathbf{s}_k^{\mathsf T}\mathbf{t}_j}
{\|\mathbf{s}_k\|\,\|\mathbf{t}_j\|}.
\end{equation}
A target sentence is target-novel when $d_{Tj}$ exceeds the threshold $\theta_\ell$ for its edition, and the same threshold applies to both workflows and both directions. Matching is not one-to-one, so a target article that restates one English sentence in two sentences has two shared sentences.

With $F_S$ and $F_T$ the source and target sentence counts and $p_T$ the share of target sentences above the threshold, the article-level outcomes are
\begin{equation}
N_T=\operatorname{round}(F_Tp_T),\quad
R_T=F_T-N_T,\quad C=R_T+N_T,\quad K=F_S+N_T.
\label{eq:sentence-stock}
\end{equation}
$N_T$ counts target-novel sentences, $R_T$ shared information, $C$ coverage, and $K$ the pairwise stock. On the same observations and controls, the coefficients add up: $\widehat\beta_C=\widehat\beta_{R_T}+\widehat\beta_{N_T}$ and $\widehat\beta_K=\widehat\beta_{F_S}+\widehat\beta_{N_T}$. We still estimate each outcome directly, so that each has its own standard error.

\subsection{Thresholds}
\label{app:threshold}

One cutoff need not work equally well in every language, so we set a threshold for each edition (\fullref{tab:measurement-thresholds}{Table}). Pooling the scores from both workflows and both directions, three rules locate the break between close matches and unmatched content: a valley between density peaks, Otsu's method, and the bend in the cumulative distribution. The threshold is the median of the three.

\begin{table}[htbp]
\centering
\caption{Matching thresholds by target edition}
\label{tab:measurement-thresholds}
\small
\begin{tabular}{lr@{\hspace{1.2cm}}lr}
\toprule
Edition & $\theta_\ell$ & Edition & $\theta_\ell$\\
\midrule
Chinese & 0.3995 & Polish & 0.4092\\
Dutch & 0.3818 & Portuguese & 0.3487\\
French & 0.4100 & Russian & 0.5252\\
German & 0.3582 & Spanish & 0.3328\\
Italian & 0.3676 & Swedish & 0.4321\\
\bottomrule
\end{tabular}
\par\vspace{6pt}\begin{minipage}{\textwidth}\setstretch{1}\footnotesize\emph{Notes:} A target sentence is unmatched when its cosine divergence from the nearest source sentence exceeds the threshold. Each edition's threshold pools both workflows and both matching directions. Values are rounded to four decimal places.\end{minipage}
\end{table}

The results do not depend on the cutoff (\fullref{tab:threshold-spline}{Table}). We shift every threshold by $\pm0.02$ and $\pm0.05$, use each rule alone, and pool one threshold across editions, on the same 386,106 pairs and with the primary controls. Under every rule, assisted articles contain more shared information and less target-novel content, and the pairwise stock is smaller. The target-novel shortfall ranges from 1.97 sentences under the cumulative-distribution rule to 3.28 when every threshold falls by 0.05, against 3.10 under the primary rule. A different cutoff only moves sentences between shared information and target-novel content, so coverage is the same under every rule.

\begin{table}[htbp]
\centering
\caption{Workflow differences under alternative thresholds}
\label{tab:threshold-spline}
\small
\setlength{\tabcolsep}{4pt}
\begin{tabularx}{\textwidth}{@{}Yrrrr@{}}
\toprule
Rule & Coverage & \shortstack{Shared\\information} & \shortstack{Target-novel\\content} & \shortstack{Pairwise\\stock} \\
\midrule
Median of three (primary) & $+4.67$ (0.07) & $+7.77$ (0.06) & $-3.10$ (0.03) & $-3.10$ (0.03) \\
$\theta_\ell-0.05$ & $+4.67$ (0.07) & $+7.95$ (0.06) & $-3.28$ (0.04) & $-3.28$ (0.04) \\
$\theta_\ell-0.02$ & $+4.67$ (0.07) & $+7.88$ (0.06) & $-3.21$ (0.03) & $-3.21$ (0.03) \\
$\theta_\ell+0.02$ & $+4.67$ (0.07) & $+7.61$ (0.06) & $-2.94$ (0.03) & $-2.94$ (0.03) \\
$\theta_\ell+0.05$ & $+4.67$ (0.07) & $+7.33$ (0.06) & $-2.66$ (0.03) & $-2.66$ (0.03) \\
Density valley only & $+4.67$ (0.07) & $+7.60$ (0.06) & $-2.93$ (0.03) & $-2.93$ (0.03) \\
Otsu only & $+4.67$ (0.07) & $+7.93$ (0.06) & $-3.26$ (0.03) & $-3.26$ (0.03) \\
Cumulative-distribution bend only & $+4.67$ (0.07) & $+6.64$ (0.06) & $-1.97$ (0.03) & $-1.97$ (0.03) \\
Pooled $\theta$ & $+4.67$ (0.07) & $+7.85$ (0.06) & $-3.18$ (0.03) & $-3.18$ (0.03) \\
\midrule
Independent mean (primary) & 17.13 & 11.57 & 5.57 & 33.58 \\
\bottomrule
\end{tabularx}
\par\vspace{6pt}
\begin{minipage}{\textwidth}
\footnotesize\emph{Notes:} Entries are assisted-minus-independent OLS coefficients in sentences, with HC3 standard errors in parentheses, on the same 386,106 article pairs at day 30 and with the primary controls. The pooled cutoff is 0.374. Coverage counts all target sentences, so it does not depend on the threshold. The final row gives independent-group means under the primary rule.
\end{minipage}
\end{table}

\subsection{Fact matching}
\label{app:infogap}
\label{app:infogap_sampling}

A sentence can mix a claim the English article contains with one it lacks. The fact measure, based on InfoGap \citep{app-samir2024locating}, splits paragraphs into single factual statements and checks whether each appears in the other article. A language model first breaks each paragraph into facts. Candidate counterparts in the other article are then retrieved using paragraph alignments and LaBSE representations \citep{app-feng2022language}, and a language model judges whether the fact matches any candidate. The comparison runs in both directions. A target fact with a counterpart counts as shared information and the rest as target-novel content, with the same accounting as for sentences. \citet{app-samir2024locating} evaluated InfoGap against human annotations.

The fact sample covers Spanish, French, Italian, and Chinese: 2,617 pairs in the source-country sample and 2,294 in the target-country sample.

\subsection{Agreement between the two measures}
\label{app:measurement-example}
\label{app:decomposition}

Consider a stylized version of the verjuice example in the main text. The English statement reads ``Verjuice is made by pressing unripe grapes,'' and the Italian sentence ``L'agresto si ottiene da uva acerba, e quello di San Miniato \`e riconosciuto prodotto agroalimentare tradizionale della Toscana'' (verjuice is made from unripe grapes, and that of San Miniato is a recognized traditional food product of Tuscany). The fact measure finds two Italian facts: the unripe grapes, which the English article shares, and the Tuscan recognition, which it lacks. Fact-level coverage is then two, shared information one, and target-novel content one. The sentence measure must classify the whole Italian sentence as either shared or target-novel, so it cannot separate the two claims.

To compare the measures article by article, we summarize each pair by a sentence divergence index (SDI):
\begin{equation}
\mathrm{SDI}_i=\frac12\left(\frac{N_{S,i}}{F_{S,i}}+\frac{N_{T,i}}{F_{T,i}}\right),
\label{eq:sdi}
\end{equation}
where $N_{S,i}$ counts English sentences with no counterpart in the target article. A complete translation with no additions has an SDI of zero, and a target that omits half the English article and adds nothing has 0.25. Computed from sentences and from facts, the index moves together: across the 4,911 pairs with both measures, the Pearson correlation is 0.697 and the Spearman correlation 0.759 (\fullref{tab:sdi_validation}{Table}). Agreement is lowest in Spanish and highest in French.

\begin{table}[htbp]
\centering
\caption{Agreement between sentence and fact divergence}
\label{tab:sdi_validation}
\small
\begin{tabular}{lrrr}
\toprule
Population & $N$ & Pearson $r$ & Spearman $\rho$\\
\midrule
Pooled & 4,911 & 0.697 & 0.759\\
Source-country sample & 2,617 & 0.611 & 0.718\\
Target-country sample & 2,294 & 0.815 & 0.819\\
Spanish & 1,459 & 0.550 & 0.647\\
French & 1,343 & 0.874 & 0.866\\
Italian & 1,023 & 0.776 & 0.818\\
Chinese & 1,086 & 0.675 & 0.691\\
\bottomrule
\end{tabular}
\par\vspace{6pt}
\begin{minipage}{\textwidth}
\footnotesize\emph{Notes:} Correlations between the SDI computed from sentence matches and from fact counts. All have $p<0.001$.
\end{minipage}
\end{table}

\section{Comparisons}
\label{app:specification}
\label{app:cross-sectional}

This section states the specification and reports the checks summarized in the main text: other adjustments for source size, finer topics, the timing of the English source, other standard errors, and comparisons within contributors. It then splits the target-novel shortfall into fewer articles with additions and fewer additions per article, and documents the heterogeneity figures.

\subsection{Specification}
\label{app:direct-decomposition}

For each sentence outcome $Y_i$, the pooled comparison is
\begin{equation}
Y_i=\alpha+\beta MT_i+f(\log(1+F_{S,i}))+\gamma_{\ell(i)}
 +\lambda_{k(i)}+\tau_{y(i)}+\varepsilon_i,
\end{equation}
where $MT_i$ equals one for assisted articles, and $\ell(i)$, $k(i)$, and $y(i)$ are the target edition, broad topic, and publication year. The function $f$, the source-size spline, is a cubic B-spline in $\log(1+F_S)$ with five degrees of freedom, and the same adjustment applies to every outcome. Fact models use the source-fact count and add the sampling stratum, which records whether an article is in the source-country or the target-country sample. The main comparisons use HC3 standard errors, and models estimated within one edition or topic drop those effects.

Because the spline absorbs the length of the English article, the pairwise-stock difference follows the target-novel difference: $-3.10$ against $-3.10$ sentences, and $-6.10$ against $-5.71$ facts. Every outcome is estimated on the same observations and controls, so the coefficients add up as in \fullref{app:text-construction}{Appendix}, and the coefficient on the English article's own length is close to zero, $-0.0004$ sentences and $-0.397$ facts.

\subsection{Source size}
\label{app:source-comparability}

Assisted articles have longer English references, so the differences could depend on how source length is adjusted. They do not (\fullref{tab:kg-source-sentences}{Table}). Replacing the spline with quartiles of source length, adding a linear source count, or comparing only articles whose English references have exactly the same number of sentences, within the same edition, topic, and year, leaves the target-novel shortfall at 3.10 sentences. The exact-count comparison keeps 361,014 pairs, and its coverage advantage is smaller, 3.47 sentences against 4.67. Comparing articles about the same Wikidata entity in different editions, with entity fixed effects, gives a shortfall of 2.63 sentences on 36,364 articles. The fact comparisons have the same signs under every adjustment.

\begin{table}[htbp]
\caption{Source comparability and within-entity comparisons (sentences)}
\label{tab:kg-source-sentences}
\centering\small
\setlength{\tabcolsep}{4pt}
\begin{tabular}{@{}lrrrrrr@{}}
\toprule
Specification & $C$ & $R_T$ & $N_T$ & $F_S$ & $K$ & $N$ \\
\midrule
Source quartiles & $+4.665$ & $+7.767$ & $-3.102$ & $-0.040$ & $-3.142$ & 386,106 \\
 & (0.077) & (0.066) & (0.032) & (0.099) & (0.107) &  \\
Quartiles + source spline & $+4.670$ & $+7.768$ & $-3.097$ & $+0.002$ & $-3.095$ & 386,106 \\
 & (0.070) & (0.060) & (0.032) & (0.006) & (0.033) &  \\
Quartiles + linear source & $+4.678$ & $+7.779$ & $-3.101$ & $-0.000$ & $-3.101$ & 386,106 \\
 & (0.070) & (0.060) & (0.032) & (0.000) & (0.032) &  \\
Exact source-count strata & $+3.466$ & $+6.566$ & $-3.100$ & $+0.000$ & $-3.100$ & 361,014 \\
 & (0.048) & (0.036) & (0.031) & (0.000) & (0.031) &  \\
Entity fixed effects + spline & $+4.631$ & $+7.262$ & $-2.631$ & $-0.007$ & $-2.637$ & 36,364 \\
 & (0.329) & (0.293) & (0.132) & (0.011) & (0.133) &  \\
\bottomrule
\end{tabular}
\par\vspace{6pt}
\begin{minipage}{\textwidth}
\footnotesize\setstretch{1}\emph{Notes:} Entries are workflow coefficients in counts, with QID-clustered CR1 standard errors in parentheses. $C$ is target-language coverage, $R_T$ shared information, $N_T$ target-novel content, $F_S$ source content, and $K=F_S+N_T$ pairwise stock. The spline rows add a five-degree-of-freedom cubic B-spline in $\log(1+F_S)$ to the baseline fixed effects. Exact-count rows compare within source-count by edition by topic by year cells that contain both workflows. Entity rows add entity fixed effects for QIDs observed in both workflows. With linear source counts or exact cells, the $K$ and $N_T$ coefficients are equal by construction.
\end{minipage}
\end{table}

\subsection{Finer topics}
\label{app:finer-topics}

The four broad topics may group articles with different room for additions. Replacing them with 64 subtopics of the English article, or comparing only within cells of subtopic, edition, and publication year that contain both workflows, leaves the shortfall between 3.09 and 3.13 sentences and between 5.70 and 6.57 facts, against 3.10 and 5.71 in the primary comparison. Coverage and shared information remain higher for assisted articles.

\subsection{Timing of the English source}
\label{app:source-timing-checks}

The English article observed at day 30 may postdate the target article. We restrict the sample in two ways. The first keeps pairs whose recorded English date precedes the target date. The second applies the same rule to independent articles and, for assisted articles, requires the CX source revision to be no later than publication. Both restrictions fall mainly on assisted articles: the first keeps 157,679 of the 193,053 assisted pairs and 191,989 of the 193,053 independent pairs. The target-novel shortfall is 3.03 sentences and 6.03 facts under the first restriction and 3.08 sentences and 5.80 facts under the second, against 3.10 and 5.71 in the full sample. Coverage and shared information remain higher for assisted articles.

\subsection{Standard errors}
\label{app:dependence}

The same entity can appear in several editions, and articles published in the same month may share conditions. Clustering by entity or by publication month, with CR1 corrections, leaves the workflow differences precisely estimated. Month clustering raises the standard errors of the sentence differences from 0.076 to 0.158 for coverage, from 0.066 to 0.141 for shared information, and from 0.032 to 0.045 for target-novel content. The sentence and fact samples contain 346,479 and 4,904 entities, published over 105 months.

\subsection{Within contributors}
\label{app:contributor-checks}

Part of the workflow difference could reflect who chooses each workflow, so we also compare articles by contributors who used both. Public revision histories identify each article's creator: for assisted articles, the account that made the CX publication, and for independent articles, the account that made the earliest revision. Registered creators are identified for 345,696 articles. In all, 3,462 contributors created articles through both workflows in the same edition, 144,397 articles: 100,188 assisted and 44,209 independent.

Holding the contributor fixed changes the differences little. With contributor fixed effects, the source-size spline, topic and year effects, and standard errors clustered by contributor within edition, assisted articles have 3.49 more sentences of coverage (95\% CI $[2.21,4.77]$), 6.58 more shared sentences ($[5.11,8.05]$), and 3.09 fewer target-novel sentences ($[2.55,3.63]$), and their pairwise stock is 3.09 sentences, or 9.0\%, smaller. The pooled comparison on the same articles gives $+3.66$, $+6.45$, and $-2.80$, and the shortfall within contributors is close to the 3.10 sentences in the primary sample.

\subsection{Incidence and amount of target-novel content}
\label{app:novelty-margins}

The shortfall could come from fewer assisted articles with any target-novel content, from less of it in those that have some, or both. Within each workflow, the share of articles with any target-novel content times the mean among them equals the overall mean, so the log gap between workflows splits into the two parts. With raw means, fewer articles with additions account for 38.4\% of the sentence gap and smaller additions for 61.6\%; for facts, the split is 9.5\% and 90.5\%.

A target-novel fact can sit inside a sentence that matches the English article, so the two measures differ mainly in how many articles contain any additions. On the same 4,911 articles, target-novel sentences appear in 84.6\% of independent and 63.3\% of assisted articles, and target-novel facts in 94.2\% and 89.5\%; 12.4\% of independent and 29.6\% of assisted articles have target-novel facts but no target-novel sentence. The gaps in amount are similar, 0.437 in logs for sentences and 0.497 for facts.

\subsection{Heterogeneity}
\label{app:followup-heterogeneity}
\label{app:topic-readership}

The source-size figure divides English references at 8, 16, and 32 sentences and fits each outcome within each group with the same controls, so the coefficients add up within groups. It and the edition figure use the 385,819 articles with usable subtopics. The target-novel shortfall is 0.69 sentences smaller in the longest group than in the shortest (95\% CI $[0.50,0.89]$).

\paragraph{Topics.}\phantomsection\label{app:native-topics}
The topic figure fits the comparison separately within each of 63 Wikipedia subtopics, 385,814 article pairs in all, controlling for edition, publication year, and the source-size spline. Each circle is one subtopic's stock shortfall, and each diamond is the equal-weighted mean of the subtopics in a broad topic. Every entity falls in only one subtopic, so the subtopic estimates are independent, and the standard error of a mean is the square root of the summed squared standard errors divided by the number of subtopics.

\paragraph{Editions.}\phantomsection\label{app:edition-information}
Target-novel content and the pairwise stock are lower for assisted articles in all ten editions. The stock difference ranges from $-8.37$ sentences in German to $-1.72$ in Swedish, and the German--Swedish difference in target-novel coefficients is $-6.64$ sentences (95\% CI $[-7.44,-5.83]$).

\section{Geographic classification}
\label{app:cultural}

The geographic analysis asks what kind of context a target article adds. It first selects articles by the countries they concern and then classifies each target-novel fact.

\subsection{Samples and classification}
\label{app:article-country-results}
\label{app:cultural-prompt}

The article-country groups in \fullref{app:topic_country}{Appendix} select the samples. The target-country sample contains 2,294 pairs, 1,091 assisted and 1,203 independent.

A language model, gpt-4.1-mini, gives each fact one label according to where its truth or meaning is anchored (\fullref{tab:geographic-codebook}{Table}). Its replacement test asks whether the statement would become false or change materially if the country were different. A named place, institution, law, award, or event can anchor a fact; the language it is written in, a nationality adjective, or a bare statistic cannot.

\begin{table}[htbp]
\caption{Geographic classification rules}
\label{tab:geographic-codebook}
\centering\small
\begin{tabularx}{\textwidth}{@{}p{0.23\textwidth}YY@{}}
\toprule
Category or boundary & Classification rule & Example\\
\midrule
General & No country-specific dependence; the language of the wording does not decide the label. & An Italian sentence reporting a generic sporting rank is General.\\
Locally grounded & The context belongs to the countries of the target language. & Passing Spain's \emph{oposiciones} to enter its civil service anchors a fact in a Spanish article.\\
Source-country & The context belongs to the English-speaking countries. & A named national institution, law, or official designation that is central to the statement.\\
Other-country & The context belongs to neither set. & A Japanese state honour.\\
Nationality and statistics & An adjective, currency, percentage, or bare statistic is not enough. & ``She is a French film actress'' and a household-income figure without a named place are General.\\
Uncertain or several anchors & Choose the most central category and lower confidence; mark an unknown entity for lookup. & An unfamiliar firm with no geographic cue is not assumed to be English-speaking.\\
\bottomrule
\end{tabularx}
\par\vspace{6pt}\begin{minipage}{\textwidth}\footnotesize\emph{Notes:} The replication package contains the full prompt and eight synthetic examples.\end{minipage}
\end{table}

Each language maps to a set of countries broader than the single target country used to select articles. English covers the United States, the United Kingdom, Ireland, Canada, Australia, and New Zealand. Spanish covers Spain, Hispanic America, and Equatorial Guinea; French covers France, the French-speaking parts of Belgium, Switzerland, and Canada, Luxembourg, Monaco, and Francophone Africa; Italian covers Italy, San Marino, Vatican City, and Ticino; and Chinese covers mainland China, Taiwan, Hong Kong, Macau, and Singapore.

To obtain counts per article, we multiply each category's share of an article's classified facts by its number of target-novel facts. Articles with no target-novel facts contribute zero.

\subsection{Agreement between coders}
\label{app:cultural-validation}

A second language-model coder labeled a stratified set of 320 facts, 80 in each language. The two coders agree on 83.8\% of facts (Cohen's $\kappa=0.759$), with $\kappa$ ranging from 0.688 in French to 0.830 in Spanish. Agreement is highest for locally grounded facts (F1 0.90) and lowest for the rare other-country category (F1 0.67).

\subsection{Counts and shares}
\label{app:cultural-results}

\fullref{tab:cultural_details}{Table} reports the results. Panel A gives the composition of the 25,865 classified target-novel facts. Panel B compares category counts per article, and all four are lower in assisted articles. Panel C compares each category's share of the classified target-novel facts.

\begin{table}[htbp]
\centering
\caption{Geographic classification of facts and workflow differences}
\label{tab:cultural_details}
\small
\begin{tabularx}{\textwidth}{Yrrrr}
\toprule
\multicolumn{5}{l}{A. Composition (\% of classified facts)}\\
& General & Local & Source & Other\\
\midrule
Target-novel facts & 21.8 & 67.2 & 4.7 & 6.4\\
\addlinespace
\multicolumn{5}{l}{B. Target-novel category counts per article ($N=2,294$)}\\
Category & $N$ & Independent mean & $\beta$ & SE\\
\midrule
General & 2,294 & 3.11 & $-1.665$ & 0.293\\
Locally grounded & 2,294 & 9.46 & $-4.503$ & 0.555\\
Source-country & 2,294 & 0.63 & $-0.337$ & 0.092\\
Other-country & 2,294 & 0.92 & $-0.505$ & 0.101\\
All categories & 2,294 & 14.12 & $-7.009$ & 0.772\\
\addlinespace
\multicolumn{5}{l}{C. Category shares of target-novel facts}\\
Category & Assisted (\%) & Independent (\%) & $\beta$ (pp) & SE (pp)\\
\midrule
General & 21.4 & 22.0 & $-1.37$ & 0.54\\
Locally grounded & 67.5 & 67.0 & $1.57$ & 0.61\\
Source-country & 5.0 & 4.5 & $0.23$ & 0.29\\
Other-country & 6.2 & 6.5 & $-0.43$ & 0.32\\
\bottomrule
\end{tabularx}
\par\vspace{6pt}
\begin{minipage}{\textwidth}
\footnotesize\emph{Notes:} Panel B reports conditional differences in counts with the source-fact spline and edition, topic, and year effects, and HC3 standard errors; every coefficient has $p<0.001$. Panel C compares shares among the 25,865 classified facts with edition effects, so a category can be smaller in count and larger in share.
\end{minipage}
\end{table}

Locally grounded facts are about two-thirds of what independent articles add, 9.46 of 14.12 target-novel facts, so the shortfall has roughly the composition of independent additions. Panel C shows the same composition in both workflows.

\section{Google Translate integration}
\label{app:integration}
\label{app:did-design}
\label{app:did-defect}

Publication months come from CX publication dates for assisted articles and from archived dates for independent articles. Intervals for the pooled changes are clustered by entity and publication month, with 31 months, and the monthly paths in the main-text figure use HC1 intervals. Joint tests of the 11 earlier months use entity-clustered covariance.

\section{Suggestion scenarios}
\label{app:simulation}
\label{app:suggestions}

\subsection{Design}
\label{app:design}

The catalog is the held-out half of the primary sample: \kzCatalog{} article pairs whose English references stay fixed. The other half, 193,172 pairs, trains the models, and all language editions of an entity fall in the same half. Each rule assigns assistance to 15\% of the catalog and the independent workflow to the rest. For the scaled observed allocation, each of the 96,582 actually assisted articles has a 29.96\% chance of retaining assistance. This brings assistance to 15\% of the held-out catalog.

\paragraph{Rankings.} With the English reference fixed, assisting article $i$ changes the amount of information a reader can access. From the reader-access equation in the main text, the change is
\begin{equation}
\Delta_i(p)=(1-p)\,\Delta C_i+p\,\Delta K_i=(1-p)\,\Delta R_{T,i}+\Delta N_{T,i},
\label{eq:suggestion-ranking}
\end{equation}
where each difference compares assisted translation with independent writing. Shared information enters coverage, while target-novel content enters both coverage and pairwise stock. The coverage ranking orders articles by the predicted change in coverage, $\Delta_i(0)$, and the stock ranking by the predicted change in pairwise stock, $\Delta_i(1)$. Two gradient-boosted regressions, one for each workflow, predict the ranked quantity from an article's language edition, broad and finer topic, English-reference length, and publication year, and the difference between the two predictions orders the articles \citep{app-kunzel2019metalearners}. The predictors exclude target-article content and sentence-matching scores. A group ranking gives every article in one of 40 edition--topic groups the same priority, set by the coefficient on assistance in a regression within the group that includes the source-size spline and publication-year effects.

\paragraph{Evaluation.} For each held-out article $i$, outcome $Y$, and workflow $a\in\{0,1\}$, the evaluation combines a predicted outcome with the observed one:
\begin{equation}
\widehat V_{ai,Y}=\widehat\mu_{a,Y}(X_i)
+\frac{\mathbb{1}(MT_i=a)}{\widehat e_a(X_i)}
\left[Y_i-\widehat\mu_{a,Y}(X_i)\right],
\label{eq:suggestion-evaluation}
\end{equation}
where $MT_i$ is the observed workflow, $X_i$ contains the article characteristics, $\widehat\mu_{a,Y}$ is the predicted outcome under workflow $a$, and $\widehat e_a$ is the estimated probability of that workflow in the primary sample. A rule's outcome is the catalog mean of $\widehat V_{1i,Y}$ over the articles it assists and $\widehat V_{0i,Y}$ over the others. The projections assume that the workflow differences estimated for articles with similar observed characteristics also apply to articles whose workflow would change under a suggestion rule. For the scaled observed allocation, the projected catalog mean is a weighted average of the observed mean and the estimated all-independent mean. The observed mean receives a weight of 29.96\%, the share of observed assistance retained. A boosted classifier estimates the workflow probability, bounded between 0.02 and 0.98; the bounds bind for 0.06\% of held-out articles. Separate boosted Poisson regressions, fitted apart from the ranking models, predict shared information and target-novel content. Coverage is their sum, and pairwise stock is the English reference plus target-novel content. Intervals use the delta method with clustering by article entity. They take the fitted models and the allocations as given, so they leave out uncertainty from training and ranking.

\paragraph{Articles that would otherwise not exist.} An absent article contributes no target content, and its English reference stays in the pairwise stock. Each rule is compared with its own catalog without assistance, in which the articles it assists are independently written, absent, or half of each. \fullref{tab:suggestions-full}{Table} repeats the main-text scenario table with intervals and adds target-novel content.

\begin{table}[htbp]
\centering
\caption{Outcomes at 15\% assistance, with intervals and target-novel content}
\label{tab:suggestions-full}
\small
\setlength{\tabcolsep}{3pt}
\begin{tabularx}{\textwidth}{@{}Y*{3}{>{\raggedleft\arraybackslash}m{0.15\textwidth}}@{}}
\toprule
Allocation & Coverage & Target-novel content & Pairwise stock\\
\midrule
\addlinespace[3pt]\multicolumn{4}{l}{\textit{A. Assisted articles replace independently written ones}}\\
Random suggestion & $+4.2$ & $-8.2$ & $-1.33$\\
 & $[+4.0, +4.4]$ & $[-8.4, -8.1]$ & $[-1.37, -1.29]$\\
Observed allocation scaled to 15\% & $+4.4$ & $-8.3$ & $-1.34$\\
 & $[+4.2, +4.6]$ & $[-8.4, -8.1]$ & $[-1.38, -1.30]$\\
Coverage ranking ($p=0$) & $+20.6$ & $-6.4$ & $-1.03$\\
 & $[+19.6, +21.5]$ & $[-7.2, -5.5]$ & $[-1.17, -0.89]$\\
Stock ranking ($p=1$) & $+10.9$ & $-3.3$ & $-0.54$\\
 & $[+10.3, +11.4]$ & $[-3.9, -2.8]$ & $[-0.63, -0.45]$\\
\addlinespace[3pt]\multicolumn{4}{l}{\textit{B. Assisted articles would otherwise not exist}}\\
Random suggestion & $+22.6$ & $+8.0$ & $+1.12$\\
 & $[+22.4, +22.8]$ & $[+7.8, +8.1]$ & $[+1.10, +1.14]$\\
Observed allocation scaled to 15\% & $+23.4$ & $+8.1$ & $+1.14$\\
 & $[+23.1, +23.7]$ & $[+7.9, +8.3]$ & $[+1.12, +1.16]$\\
Coverage ranking ($p=0$) & $+74.4$ & $+16.6$ & $+2.22$\\
 & $[+72.9, +75.9]$ & $[+15.9, +17.2]$ & $[+2.14, +2.30]$\\
Stock ranking ($p=1$) & $+37.5$ & $+10.6$ & $+1.54$\\
 & $[+36.7, +38.3]$ & $[+10.2, +11.1]$ & $[+1.48, +1.60]$\\
\bottomrule
\end{tabularx}
\figurenotes{Entries are percentage changes from the same catalog without assistance. An absent article's English reference stays in the pairwise stock. All-independent means are 17.52, 5.63, and 34.77 sentences. Brackets contain 95\% pointwise delta-method intervals clustered by entity.}
\end{table}

\subsection{Rankings by reader access and by group}
\label{app:ladder}

\fullref{tab:ladder}{Table} reports article rankings for three intermediate levels of access to the English reference. With the English reference fixed, $\Delta K_i=\Delta N_{T,i}$. Models trained on $w\,\Delta C_i/\bar C+(1-w)\,\Delta N_{T,i}/\bar N_T$, where $\bar C$ and $\bar N_T$ are training-sample independent means, target the order in \eqref{eq:suggestion-ranking} when $(1-p)/p=(w/\bar C)/\big((1-w)/\bar N_T\big)$. The training weights $w=0.75$, $0.50$, and $0.25$ correspond to reader access shares of approximately $p=0.51$, $0.76$, and $0.90$, respectively. When assisted articles would otherwise be written independently, the ranking for a reader who can access about three-quarters of the additional English information ($p=0.76$) raises coverage by \kzMidCov\% and reduces pairwise stock by \kzMidStock\% relative to the all-independent catalog. The coverage ranking raises coverage by \kzCovRankCov\% and reduces stock by \kzCovRankStock\%. The median suggested reference has \kzCovMedian{} sentences at $p=0$, \kzMidMedian{} at $p=0.76$, \kzNinetyMedian{} at $p=0.90$, and \kzStockMedian{} at $p=1$. As access to the English reference increases, the ranking shifts toward the Spanish and Chinese editions. The coverage and stock rankings share \kzOverlap\% of their assisted articles.

Group rankings do much less. The group ranking for the reader of the target language raises coverage by \kzGroupCovCov\%, against \kzCovRankCov\% for the coverage ranking. The group ranking for the reader of both languages lowers target-novel content by \kzGroupStockNov\%, about halfway between random suggestion and the stock ranking, and raises coverage by \kzGroupStockCov\%, less than random suggestion does.

In the replacement case, suggesting the longest English references first yields nearly as much coverage as the coverage ranking, with a slightly larger projected loss in pairwise knowledge stock.

\begin{table}[htbp]
\centering
\caption{Rankings by reader access, group, and reference length}
\label{tab:ladder}
\small
\setlength{\tabcolsep}{3pt}
\begin{tabularx}{\textwidth}{@{}Y*{3}{>{\raggedleft\arraybackslash}m{0.14\textwidth}}*{3}{>{\raggedleft\arraybackslash}m{0.085\textwidth}}@{}}
\toprule
Ranking & Coverage & Target-novel content & Pairwise stock & Median length & Spanish (\%) & Chinese (\%)\\
\midrule
Articles, $p=0$ & $+20.6$ & $-6.4$ & $-1.03$ & 68 & 33 & 2\\
 & $[+19.6, +21.5]$ & $[-7.2, -5.5]$ & $[-1.17, -0.89]$ & & & \\
Articles, $p=0.51$ & $+20.3$ & $-5.7$ & $-0.92$ & 67 & 34 & 3\\
 & $[+19.4, +21.3]$ & $[-6.5, -4.8]$ & $[-1.06, -0.78]$ & & & \\
Articles, $p=0.76$ & $+19.3$ & $-4.7$ & $-0.76$ & 64 & 37 & 6\\
 & $[+18.4, +20.2]$ & $[-5.5, -3.9]$ & $[-0.90, -0.62]$ & & & \\
Articles, $p=0.90$ & $+16.2$ & $-4.1$ & $-0.67$ & 55 & 41 & 11\\
 & $[+15.5, +17.0]$ & $[-4.9, -3.4]$ & $[-0.79, -0.55]$ & & & \\
Articles, $p=1$ & $+10.9$ & $-3.3$ & $-0.54$ & 35 & 44 & 20\\
 & $[+10.3, +11.4]$ & $[-3.9, -2.8]$ & $[-0.63, -0.45]$ & & & \\
\addlinespace[4pt]
Groups, $p=0$ & $+6.3$ & $-7.7$ & $-1.24$ & 17 & 20 & 0\\
 & $[+5.8, +6.8]$ & $[-8.2, -7.1]$ & $[-1.34, -1.15]$ & & & \\
Groups, $p=1$ & $+3.1$ & $-5.7$ & $-0.92$ & 17 & 48 & 44\\
 & $[+2.7, +3.5]$ & $[-6.1, -5.2]$ & $[-0.99, -0.84]$ & & & \\
\addlinespace[4pt]
Longest English references first & $+19.2$ & $-6.9$ & $-1.12$ & 75 & 31 & 12\\
 & $[+18.2, +20.3]$ & $[-7.8, -6.0]$ & $[-1.27, -0.97]$ & & & \\
\bottomrule
\end{tabularx}
\figurenotes{The first three columns are percentage changes from the all-independent catalog when the ranking assigns assistance to 15\% of articles that would otherwise be independently written. Median length is the median number of sentences in the English references of the assisted articles; the other articles have medians of 14 to 17. The last two columns give the shares of assisted articles from the Spanish and Chinese editions, which hold 33\% and 8\% of the catalog. Group rankings give every article in one of 40 edition--topic groups the same priority. Brackets contain 95\% pointwise delta-method intervals clustered by entity.}
\end{table}

\subsection{Half of the assisted articles would otherwise be absent}
\label{app:half-absent}

\fullref{tab:half-absent}{Table} considers the intermediate case in which half the assisted articles would otherwise be absent. Every allocation raises coverage. Both rankings raise target-novel content and pairwise stock. The coverage ranking raises stock by \kzHalfCovRankStock\% and the stock ranking by \kzHalfStockRankStock\%, while stock falls by \kzHalfObservedStock\% under the observed allocation and by \kzHalfRandomStock\% under random suggestion.

\begin{table}[htbp]
\centering
\caption{Outcomes when half of the assisted articles would otherwise be absent}
\label{tab:half-absent}
\small
\setlength{\tabcolsep}{3pt}
\begin{tabularx}{\textwidth}{@{}Y*{3}{>{\raggedleft\arraybackslash}m{0.15\textwidth}}@{}}
\toprule
Allocation & Coverage & Target-novel content & Pairwise stock\\
\midrule
Random suggestion & $+12.7$ & $-0.8$ & $-0.12$\\
 & $[+12.5, +12.9]$ & $[-0.9, -0.6]$ & $[-0.14, -0.09]$\\
Observed allocation scaled to 15\% & $+13.1$ & $-0.8$ & $-0.12$\\
 & $[+12.9, +13.3]$ & $[-0.9, -0.6]$ & $[-0.14, -0.09]$\\
Coverage ranking ($p=0$) & $+42.6$ & $+3.8$ & $+0.57$\\
 & $[+41.5, +43.6]$ & $[+3.2, +4.5]$ & $[+0.47, +0.67]$\\
Stock ranking ($p=1$) & $+22.8$ & $+3.2$ & $+0.49$\\
 & $[+22.1, +23.4]$ & $[+2.7, +3.6]$ & $[+0.42, +0.56]$\\
\bottomrule
\end{tabularx}
\figurenotes{Entries are percentage changes from each rule's own catalog without assistance, in which half of the assisted 15\% are independently written and half are absent. Brackets contain 95\% pointwise delta-method intervals clustered by entity.}
\end{table}

\FloatBarrier

\subsection{Other assistance rates and evaluation methods}
\label{app:rates}

\begin{figure}[!htbp]
\centering
\caption{Coverage and target-novel content relative to random suggestion}
\label{fig:rates}
\begingroup
\definecolor{scenarioTarget}{HTML}{117733}
\definecolor{scenarioBoth}{HTML}{CC6677}
\fontsize{9}{11}\selectfont
\begin{tikzpicture}[baseline=-0.5ex]
\draw[scenarioTarget,line width=.60mm,dash pattern=on 2.4mm off 2.4mm] (0,0)--(8.1mm,0);
\draw[fill=scenarioTarget,draw=white,line width=.25mm] (4.05mm,1.0mm)--(5.05mm,-.75mm)--(3.05mm,-.75mm)--cycle;
\end{tikzpicture}\hspace{3pt}Coverage ranking ($p=0$)\hspace{12pt}%
\begin{tikzpicture}[baseline=-0.5ex]
\draw[scenarioBoth,line width=.60mm,dash pattern=on .60mm off 1.8mm on 2.4mm off 1.8mm] (0,0)--(8.1mm,0);
\draw[fill=scenarioBoth,draw=white,line width=.25mm] (3.15mm,-.9mm) rectangle (4.95mm,.9mm);
\end{tikzpicture}\hspace{3pt}Stock ranking ($p=1$)
\par\endgroup\vspace{3pt}
\begin{subfigure}[t]{3.01in}
\centering\caption{Coverage}
\includegraphics[width=\linewidth]{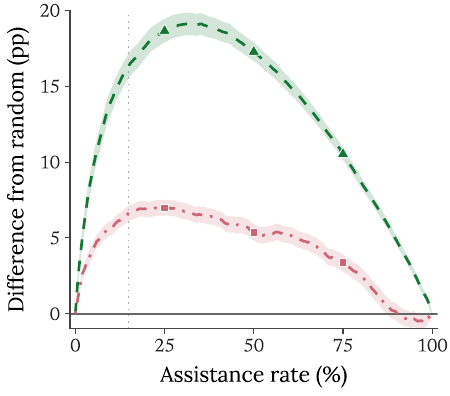}
\end{subfigure}\hspace{0.13in}%
\begin{subfigure}[t]{3.01in}
\centering\caption{Target-novel content}
\includegraphics[width=\linewidth]{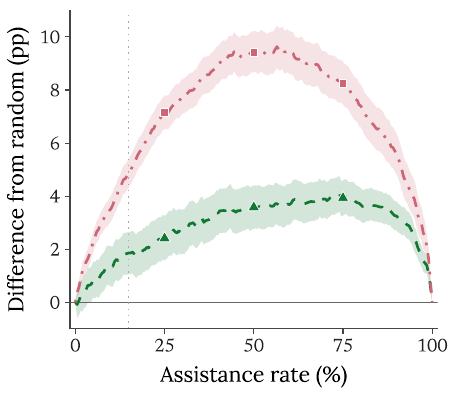}
\end{subfigure}
\figurenotes{Lines show each ranking minus random suggestion at the same assistance rate, in percentage points of each outcome's all-independent mean, when assisted articles replace independently written ones. Vertical scales differ across panels; the vertical reference marks 15\% assistance. Bands are 95\% pointwise delta-method intervals clustered by article entity, conditional on the fitted models and allocations.}
\end{figure}
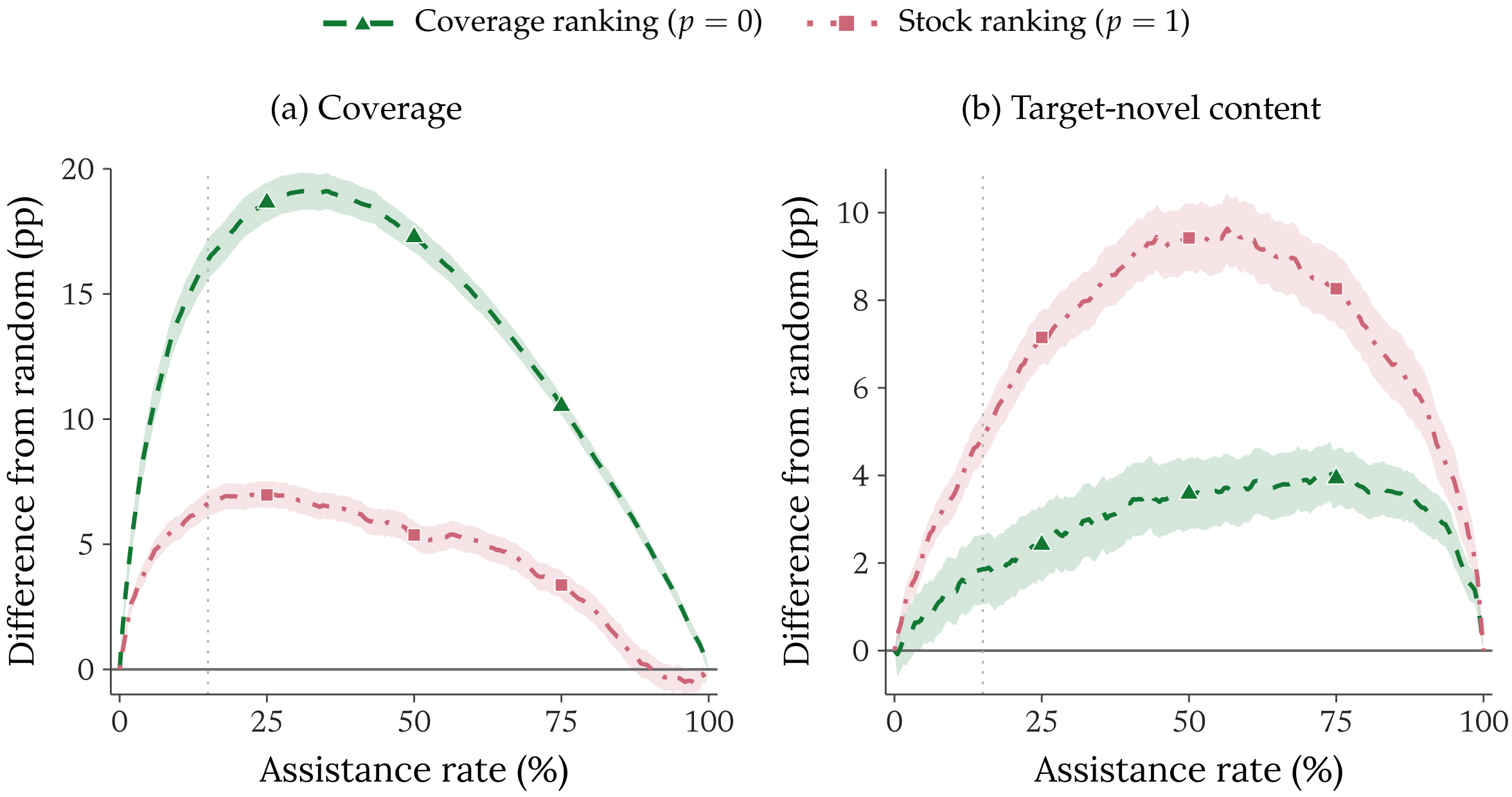

\fullref{fig:rates}{Figure} compares the two rankings with random suggestion at every assistance rate. The two rankings and random suggestion coincide when none or all of the catalog is assisted. Relative to random suggestion, the coverage ranking's advantage in coverage peaks near \kzCovPeakRate\% assistance. The stock ranking's advantage in target-novel content peaks near \kzNovPeakRate\%. At 15\% the two rankings stay ahead of random suggestion on both outcomes.

The results change little with the evaluation method (\fullref{tab:methods}{Table}). Averaging the predicted outcomes alone, or reweighting the observed outcomes alone, moves each entry by \kzMethodMaxMove{} percentage points or less. Bounding the workflow probabilities at 0.01 and 0.99, or at 0.05 and 0.95, leaves the rounded results unchanged.

\begin{table}[htbp]
\centering
\caption{Outcomes at 15\% assistance under three evaluation methods}
\label{tab:methods}
\small
\setlength{\tabcolsep}{3pt}
\begin{tabularx}{\textwidth}{@{}Y*{6}{>{\raggedleft\arraybackslash}m{0.095\textwidth}}@{}}
\toprule
 & \multicolumn{2}{c}{Combined} & \multicolumn{2}{c}{Predictions only} & \multicolumn{2}{c}{Weighting only}\\ \cmidrule(lr){2-3}\cmidrule(lr){4-5}\cmidrule(l){6-7}
Ranking & Coverage & Target-novel & Coverage & Target-novel & Coverage & Target-novel\\
\midrule
Coverage ranking ($p=0$) & $+20.6$ & $-6.4$ & $+19.6$ & $-6.7$ & $+21.8$ & $-6.0$\\
Stock ranking ($p=1$) & $+10.9$ & $-3.3$ & $+10.8$ & $-2.6$ & $+11.2$ & $-3.4$\\
\bottomrule
\end{tabularx}
\figurenotes{Entries are percentage changes from the all-independent catalog. The combined method is the evaluation used in the text. Predictions only averages the predicted outcomes; weighting only reweights the observed outcomes by the estimated workflow probabilities.}
\end{table}

\FloatBarrier

\renewcommand{\FloatBarrier}{}
\setstretch{1.1}

\end{document}